\documentclass[10pt,twocolumn,letterpaper]{article}

\usepackage[pagenumbers]{cvpr}

\usepackage{colortbl}
\usepackage{multirow}
\newcommand{\tablestyle}[2]{\setlength{\tabcolsep}{#1}\renewcommand{\arraystretch}{#2}\centering\footnotesize}
\newcommand{\shline}{\noalign{\hrule height 1pt}}

\makeatletter
\renewcommand\paragraph{\@startsection{paragraph}{4}{\z@}{0.75ex \@plus .5ex \@minus .2ex}{-1em}{\normalfont\normalsize\bfseries}}
\def\cvprsection{\@startsection{section}{1}{\z@}{-8pt plus -2pt minus -2pt}{5pt}{\large\bf}}
\def\cvprsubsection{\@startsection{subsection}{2}{\z@}{-6pt plus -2pt minus -2pt}{4pt}{\elvbf}}
\newcommand{\latespacing}{\renewcommand\paragraph{\@startsection{paragraph}{4}{\z@}{3.25ex \@plus .5ex \@minus .2ex}{-1em}{\normalfont\normalsize\bfseries}}}
\newcommand{\discussionspacing}{\def\cvprsection{\@startsection{section}{1}{\z@}{-10pt plus -2pt minus -2pt}{7pt}{\large\bf}}\setlength{\parskip}{2pt plus 1pt}}
\makeatother

\providecommand{\rev}[1]{#1}

\definecolor{cvprblue}{rgb}{0.21,0.49,0.74}
\usepackage[pagebackref,breaklinks,colorlinks,allcolors=cvprblue]{hyperref}

\def\confName{CVPR}
\def\confYear{2027}

\title{Registers Are More Valuable Than You Think: Out-of-Distribution Robustness in Pathology Foundation Models}

\author{
Timing Yang\textsuperscript{1} \quad
Wenchao Han\textsuperscript{2} \quad
Reyhan Kevser Keser\textsuperscript{2} \quad
Xiaoxian Zhao\textsuperscript{3} \quad
Sen Xiong\textsuperscript{4} \\
Alan Yuille\textsuperscript{1} \quad
Aaron M. Gruver\textsuperscript{4} \quad
Eric D. Hsi\textsuperscript{2} \quad
Feng Wang\textsuperscript{1*} \quad
Jansen Seheult\textsuperscript{2*} \\[0.5em]
\textsuperscript{1}Johns Hopkins University \\
\textsuperscript{2}Department of Laboratory Medicine and Pathology, Mayo Clinic, MN, USA \\
\textsuperscript{3}Wake Forest University School of Medicine \quad
\textsuperscript{4}Eli Lilly and Company
}

\begin{document}
\maketitle
\begingroup
\renewcommand{\thefootnote}{*}
\urlstyle{same}
\footnotetext{Co-corresponding authors.\newline Code: \url{https://github.com/yangtiming/PathRegistersAttn}}
\endgroup
\begin{abstract}
Self-supervised foundation models have become the default starting point of computational pathology, yet their representations encode not only the tissue but also how the slide was stained and scanned, so that a downstream model trained on one source degrades on slides from another. Existing remedies either change only the colour of the image or require scanner labels, paired scans or costly retraining of the foundation model. Yet the foundation models themselves may offer an alternative. As Vision Transformer-based models, they output registers, extra tokens that absorb internal noise and are routinely discarded. We ask whether this output is useful under distribution shift. To this end, we analyse how the tokens of pathology foundation models respond to controlled changes in acquisition, and find that the registers are robust to distribution shift while retaining the tissue information. We further propose register attention, a lightweight module that learns the useful information from the registers. On five out-of-distribution tasks, the registers prove robust, and register attention improves over the standard output of six pathology foundation models in most cases. These results call for viewing registers in pathology foundation models not as a by-product to discard, but as a robust representation in their own right.
\end{abstract}

\section{Introduction}
\label{sec:intro}

Self-supervised foundation models pretrained on large collections of histology images have become the default starting point of computational pathology, serving as the feature extractor for tasks that range from tissue classification and biomarker prediction to slide-level diagnosis~\cite{chen2024uni,zimmermann2024virchow2,hoptimus0,xu2024gigapath}. What these models encode, however, is not only the tissue but also non-biological properties of how the slide was prepared and digitised. Scanners from different vendors differ in colour, brightness, contrast and sharpness, and staining leaves its own trace; rescanning the same tissue on another device can therefore move its embedding far from where it was~\cite{komen2025pathorob,dejong2025unrobust,howard2021signatures}. As a result, a downstream model trained on data from one source loses much of its accuracy when it is applied to slides prepared and scanned elsewhere.

Several lines of work have tried to close this gap. Image-level methods normalise or augment the stain appearance~\cite{macenko2009method,reinhard2001color,tellez2019quantifying,shaban2019staingan}; other methods add an adversarial or contrastive objective across paired scans to remove acquisition information from the features~\cite{ganin2015dann,carloni2025scangen};
 and recent work fine-tunes the foundation model itself~\cite{filiot2026robustifying}. The latter two approaches need scanner labels or paired data, or they retrain the foundation model. Such data are limited and specific to the domain in which they were collected, and paired data can themselves introduce new biases.
\textit{We ask whether the foundation model already contains a signal that can address this shift without additional supervision.}

To answer this, we turn to one kind of token in Vision Transformers that has been consistently overlooked: the registers, additional tokens appended to the input sequence.
Vision Transformers tend to store global information in background patches with little content, leaving high-norm artefacts among the patch features; registers were introduced to take over this role and are discarded at the output~\cite{darcet2024registers}. Since then, they have served as a sink for artefacts and outlier activations~\cite{chen2025phreg,kim2025regcache,sun2024massive}, and pathology foundation models have inherited this practice~\cite{zimmermann2024virchow2,zhang2025trident}. This assumes that the registers carry nothing of value. Whether they also record useful information (e.g., tissue morphology) has not been systematically studied.

We study this question and find that the registers carry far more than this practice assumes. When the same tissue is scanned on different scanners or stained differently, the registers are less affected by these changes than the class token. The training objective of the class token leads it to retain the acquisition offset, whereas the registers are less bound by this constraint. Registers are therefore not an empty sink but a more robust representation. However, using the registers directly is not enough. The registers carry not only useful information (e.g., tissue morphology) but also unwanted signals (e.g., high-norm artefacts and scanner traces), and which of them are reliable differs across foundation models and tasks. We therefore propose register attention, a lightweight module that extracts the useful information from the registers of each tile. Using only the register tokens as input, register attention outperforms the class token in most cases across six pathology foundation models and five out-of-distribution downstream tasks.
Our contributions are as follows:
\begin{itemize}
\item We offer a new understanding of registers in pathology foundation models, revealing that they are a valuable representation that remains robust under acquisition shift.
\item We provide a theoretical analysis of this phenomenon, showing how the training objectives of foundation models determine which information is preserved under acquisition shift.
\item We propose register attention, a lightweight module that learns which registers to rely on and improves performance on out-of-distribution downstream tasks without changing the foundation model.
\end{itemize}
\section{Related Work}
\label{sec:related}

\paragraph{Self-supervised foundation models in pathology.}
Self-supervised learning has moved from pretext tasks~\cite{gidaris2018rotation,noroozi2016jigsaw,zhang2016colorization} to contrastive learning and self-distillation~\cite{chen2020simclr,caron2020swav,grill2020byol,caron2021dino} and to masked image modelling~\cite{he2022mae,xie2022simmim,bao2021beit,zhou2022ibot}. Early work in computational pathology reused networks pretrained on natural images such as ImageNet; because histology looks very different from natural images, the field has since moved to self-supervised pretraining directly on histology images~\cite{wang2022ctranspath,filiot2023phikon}. Since then, progress has come mainly from larger data and models~\cite{chen2024uni,zimmermann2024virchow2,xu2024gigapath,hoptimus0,nechaev2024hibou,karasikov2025midnight,kapse2026genbio} and from distilled smaller models~\cite{filiot2025h0mini}. Most of these models build on DINOv2~\cite{oquab2023dinov2}, in which the class token is trained by cross-view self-distillation and the patch tokens by masked prediction. Downstream tasks usually read only the class token, or its concatenation with the patch mean~\cite{komen2025pathorob,marza2025thunder,vaidya2025threads}. The registers, in contrast, have never been seriously considered, neither in the design nor in the evaluation of these models.

\paragraph{Registers in Vision Transformers.}
Registers were introduced to hold the global information that Vision Transformers otherwise store in background patches, which removes high-norm artefacts from the patch features~\cite{darcet2024registers}. They have since become the default in DINOv2 and DINOv3~\cite{oquab2023dinov2,simeoni2025dinov3} and are used as a tool to absorb artefacts or outlier activations~\cite{chen2025phreg,kim2025regcache,sun2024massive}, while their own output is discarded. Recent work in natural images has begun to read the registers as a representation~\cite{jiang2025trainedregisters,lappe2025decoupling,yellapragada2025registers,hong2026regtoken,wang2026vggtomega,huang2025forgery,parodi2026zeroablation,baxevanakis2026registers,fesser2026sinks}, including evidence that patches exchange information through the registers~\cite{yang2026rats}. In medical imaging, by contrast, registers have received little attention. Most pathology foundation models carry registers, yet the official code and feature-extraction tools discard them~\cite{zimmermann2024virchow2,zhang2025trident}; only isolated studies have read the register mean~\cite{aswolinskiy2025msi,vig2026pseudotime}, without a per-register analysis or a controlled acquisition shift.

\paragraph{Acquisition shift in pathology foundation models.}
Where a slide comes from leaves a recognisable mark in the features of deep networks; this was already shown for supervised models~\cite{howard2021signatures,dehkharghanian2023biased,aubreville2023midog}. Foundation models have not removed this mark. Their features tend to group images by the hospital they come from rather than by the underlying biology, and a downstream model trained on data from one hospital becomes less accurate on data from another~\cite{komen2024batch,komen2025pathorob,dejong2025unrobust,yajnik2026brittle,umer2025lymphoma,meseguer2025ai4skin,chai2026sarcoma}. Datasets in which the same slides are scanned on several devices make this explicit: changing only the scanner or the stain moves the features of the same tissue~\cite{ochi2024plism,scorpion2025,thiringer2026scanner,witte2026cracks}. Existing remedies fall short in different ways. Stain normalisation and augmentation change only the colour of the image~\cite{reinhard2001color,macenko2009method,vahadane2016structure,tellez2019quantifying,shen2022randstainna,shaban2019staingan,wagner2021histaugan}, and bring little improvement once the features come from a foundation model. Methods that train an extra module on the features need scanner labels, paired scans or text~\cite{ganin2015dann,lafarge2017dann,otalora2019staining,carloni2025scangen,murchan2024combat,huang2025flex,zhang2026glmp}. Methods that fine-tune or retrain the foundation model need new training data~\cite{filiot2026robustifying,filiot2025h0mini,dippel2024rudolfv,alber2025atlas,hoptimus1}, which can bring biases of its own. In contrast, our approach requires no change to the foundation model and no additional data: it only reads the registers that the model already computes.

\section{Method}
\label{sec:method}

We first analyse how the acquisition shift enters the tokens of a pathology foundation model (Sec.~\ref{sec:dcac}). We show that the training objective of each token determines how much of this shift it retains. We then introduce register attention, which extracts the useful information from the registers for downstream tasks (Sec.~\ref{sec:regattn}).

\subsection{How the acquisition shift enters the tokens}
\label{sec:dcac}

\begin{figure*}[!h]
  \centering
  \includegraphics[width=0.9\textwidth]{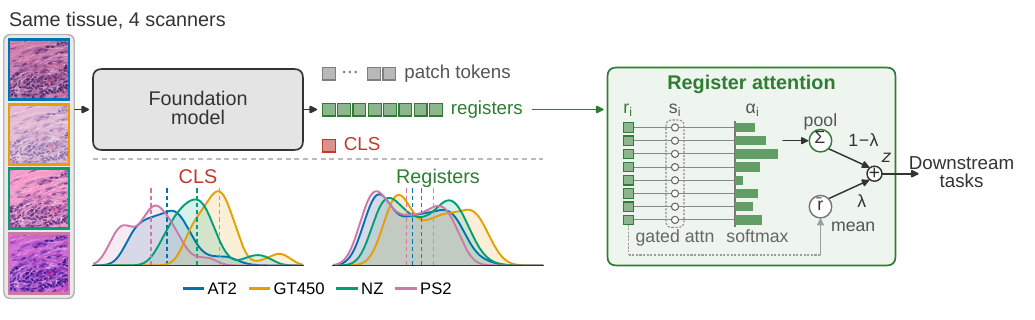}%
  \caption{\textbf{Overview.} Left: the same tissue imaged on different scanners shifts the class token more than the registers. Right: since registers carry both useful information and unwanted signals, register attention learns to weight them into a tile embedding for the downstream task.}
  \label{fig:teaser}
\end{figure*}

A pathology tile is made of tissue structures such as nuclei, stroma and vessels, which vary from position to position and carry the diagnostic information; image acquisition adds a layer of imaging properties that is unrelated to the tissue and uniform over the whole tile (colour, brightness, contrast, sharpness). A ViT splits the tile into $N$ patch tokens and processes them, together with a global class token (CLS) and several register tokens, through stacked self-attention. Borrowing from signal processing, we decompose each patch token, which mixes tissue and acquisition information, into a direct component (DC), the mean of all patch tokens over the tile, and an alternating component (AC), its deviation from this mean, which reflects the local tissue and averages to zero over the tile. Since the acquisition (scanner, staining, site) acts uniformly over the tile, we model it to first order as a single offset, the acquisition offset, added to every patch token:
\begin{equation}
  p^{(s)}_j=\bar t+\delta_s+\tilde p_j,\qquad \sum_{j=1}^{N}\tilde p_j=0 ,
  \label{eq:dcac}
\end{equation}
where $\bar t$ is the tissue mean and $\delta_s$ the acquisition offset of condition $s$, which together form the DC, and $\tilde p_j$ is the AC. 

On tiles imaged on four scanners, the scanner is easier to identify from the DC than from the AC (balanced accuracy 0.999 vs.\ 0.80): the scanner information sits mainly in the DC, so \eqref{eq:dcac} is a reasonable approximation. The question thus becomes how much DC and how much AC the global tokens, CLS and registers, read from the patches.
Through attention, a global token reads the patches as a weighted average with weights $w_j$ that sum to one. Writing each weight as the uniform value $1/N$ plus a deviation $d_j = w_j - 1/N$ and inserting \eqref{eq:dcac}, the uniform part reads only the DC, since the AC averages to zero (Appendix~\ref{app:dcac}):
\begin{equation}
  \sum_{j=1}^{N}w_j\,p^{(s)}_j=\bar t+\delta_s+\sum_{j=1}^{N}d_j\,\tilde p_j .
  \label{eq:readout}
\end{equation}
\paragraph{Class token.}
The class token is trained with the DINO loss. Two random crops $u$ and $u'$ are taken from the same image; the prototype distribution of the student's class token on $u$ is matched to that of the teacher on the other global crop $u'$:
\begin{equation}
  \mathcal L_{\text{DINO}}=-\sum_{k}P^{t}_k(u')\,\log P^{s}_k(u).
  \label{eq:dino}
\end{equation}
Minimising this loss pulls the class tokens of the two crops together, so it constrains only their difference. Let $y_{\text{cls}}(u)$ and $y_{\text{cls}}(u')$ denote what the class token reads on crops $u$ and $u'$. The tissue mean of each crop splits into the average tissue of the whole image and a crop-specific part, $\bar t_u=\bar t_I+e_u$. Both crops share $\bar t_I$ and the acquisition offset $\delta_s$ but differ in $e_u$ and the AC, so subtracting \eqref{eq:readout} for the two crops cancels $\bar t_I$ and $\delta_s$:
\begin{equation}
  y_{\text{cls}}(u)-y_{\text{cls}}(u')=\big(e_u-e_{u'}\big)+\sum_{j}d_j\big(\tilde p^{\,u}_j-\tilde p^{\,u'}_j\big).
  \label{eq:dino_diff}
\end{equation}
Making this difference zero removes the AC and the crop-specific part of the tissue. Since $\bar t_I$ and $\delta_s$ cancel in the difference, the loss has no effect on them, and the class token keeps the DC:
\begin{equation}
  y_{\text{cls}}\approx\bar t_I+\delta_s .
  \label{eq:cls_dc}
\end{equation}
During training, the two crops always come from the same scan, so the model is never taught to give the same output for the same tissue under different acquisitions. Under a new acquisition $s'$, by \eqref{eq:cls_dc},
\begin{equation}
  \Delta y_{\text{cls}}\approx\delta_{s'}-\delta_s ,
  \label{eq:cls_shift}
\end{equation}
This is a systematic shift of the whole distribution that leaves the relations between tissues unchanged (Fig.~\ref{fig:teaser}).

\paragraph{Patch tokens.}
Patch tokens are trained with the iBOT loss, in which the student predicts the teacher's token at each masked position. What has to be recovered is all the information at this position, so the patch token keeps both the DC and the AC of its own position:
\begin{equation}
  p_j=\bar t+\delta_s+\tilde p_j .
  \label{eq:patch}
\end{equation}
Since the iBOT target contains the acquisition offset, the patch token learns it to some extent, for example variations across devices and stains. Compared with $\bar t_I+\delta_s$ kept by the class token \eqref{eq:cls_dc}, the patch token contains more tissue information with the same acquisition offset, and is therefore less affected by the acquisition.

\paragraph{Registers.} Registers read the patches through attention as the class token does, so by \eqref{eq:readout} they also receive the full acquisition offset. Unlike the class token and the patch tokens, however, the registers are not constrained by any training objective: what they learn is left entirely to the gradients passed back by the tokens that read them, namely the $N$ patch tokens, which carry the iBOT gradient, and the class token, which carries the DINO gradient:
\begin{equation}
  \frac{\partial\mathcal L}{\partial y_r}\approx
  \sum_{j=1}^{N}a_{j\to r}\,(W^V)^{\top}g_j
  \;+\;a_{\text{cls}\to r}\,(W^V)^{\top}g_{\text{cls}} ,
  \label{eq:reg_grad}
\end{equation}
where $a_{q\to r}$ is the attention token $q$ gives to register $r$, $g_q$ the gradient of the loss with respect to token $q$, with $q$ a patch token $j$ or the class token, and $W^V$ the value projection. What a register learns depends on which tokens read it. Since the patch tokens far outnumber the class token, the registers are read mainly by them. Most registers keep the tissue, whereas a few differentiate into sinks for the acquisition offset, \eg, $r_4$ of UNI2-h (Fig.~\ref{fig:tsne_registers}).

\subsection{Register attention}
\label{sec:regattn}

A pathology foundation model with registers~\cite{darcet2024registers} turns a tile into a class token $y_{\text{cls}}$, $R$ register tokens $r_1,\dots,r_R\in\mathbb R^D$ and the patch tokens (Fig.~\ref{fig:teaser}). To make out-of-distribution tasks more robust, we use a tile embedding $z\in\mathbb R^D$ read from the registers as the input of the downstream task. Since the registers carry not only useful information (\eg, tissue morphology) but also unwanted signals (\eg, the acquisition offset, and outliers), and which registers are reliable differs across foundation models, no fixed register is the right choice for every model. To stay robust without selecting a specific register, we propose register attention, which learns a weighting of the registers of each tile and outputs the tile embedding $z$. It scores the registers of a tile with a gated attention network~\cite{ilse2018abmil,lu2021clam} (Fig.~\ref{fig:teaser}, right). Each register is first projected to a hidden vector,

\begin{equation}
  h_i=\operatorname{ReLU}(W_1 r_i+b_1),\qquad W_1\in\mathbb R^{d_h\times D},
  \label{eq:ra_hidden}
\end{equation}
and given the score
\begin{equation}
  s_i=w^{\top}\big(\tanh(Vh_i)\odot\sigma(Uh_i)\big),
  \label{eq:ra_score}
\end{equation}
where $V,U\in\mathbb R^{d_a\times d_h}$ and $w\in\mathbb R^{d_a}$, $\sigma$ is the sigmoid and $\odot$ the element-wise product. A softmax over the registers of the tile gives the weights
\begin{equation}
  \alpha_i=\frac{\exp(s_i)}{\sum_{j=1}^{R}\exp(s_j)} .
  \label{eq:ra_weight}
\end{equation}
The registers are then pooled with these weights:
\begin{equation}
  p=\sum_{i=1}^{R}\alpha_i\,r_i .
  \label{eq:ra_pool}
\end{equation}
Finally, the pooled register is mixed with the register mean $\bar r=\frac1R\sum_{i=1}^{R}r_i$,
\begin{equation}
  z=\lambda\,\bar r+(1-\lambda)\,p ,
  \label{eq:ra_mix}
\end{equation}
where $\lambda\in[0,1]$ is a hyperparameter. The module provides a stable register feature embedding and is trained with the downstream model under the task loss.

\section{Experiment}
\label{sec:exp}

\subsection{Setup}
\label{sec:setup}

We study six pathology foundation models with registers: UNI2-h~\cite{chen2024uni}, GenBio-PathFM~\cite{kapse2026genbio}, Virchow2~\cite{zimmermann2024virchow2}, H-optimus-0~\cite{hoptimus0}, Hibou-L~\cite{nechaev2024hibou} and our in-house model. We evaluate them on three datasets that image the same tissue under different acquisition conditions: a multi-scanner lymphoma cohort, PLISM~\cite{ochi2024plism} and SCORPION~\cite{scorpion2025}. We measure how much a token is affected by the acquisition with four metrics: paired cosine, relative drift, cross-condition retrieval (R@1) and $k$-NN mixing (details in Appendix~\ref{sec:models},~\ref{sec:datasets} and~\ref{sec:metrics}). For the downstream tasks, we use five out-of-distribution benchmarks: prostate cancer grading (PANDA), DLBCL cell of origin, BRAF mutation prediction, mitotic figure classification (MIDOG++) and colorectal tissue classification (CRC-100K), each following its reference protocol (Appendix~\ref{sec:supp_exp2}).

\begin{table*}[!t]
\centering
\def\hl{\cellcolor{cvprblue!12}}
\vspace{-0.2cm}
\tablestyle{4pt}{1.08}
\resizebox{\linewidth}{!}{%
\begin{tabular}{lcl|cccc|cccc|cccc}
\multirow{2}{*}{Model} & \multirow{2}{*}{\#Reg.} & \multirow{2}{*}{Token} & \multicolumn{4}{c|}{Lymphoma (4 scanners)} & \multicolumn{4}{c|}{PLISM (7 scanners)} & \multicolumn{4}{c}{SCORPION (5 scanners)} \\
& & & cos$\uparrow$ & drift$\downarrow$ & R@1$\uparrow$ & mix$\downarrow$ & cos$\uparrow$ & drift$\downarrow$ & R@1$\uparrow$ & mix$\downarrow$ & cos$\uparrow$ & drift$\downarrow$ & R@1$\uparrow$ & mix$\downarrow$ \\
\shline
  &  & CLS & 0.596 & 0.741 & 0.812 & 0.988 & 0.747 & 0.534 & 0.861 & 0.825 & 0.813 & 0.505 & \textbf{0.991} & 0.799 \\
\multirow{-2}{*}{UNI2-h} & \multirow{-2}{*}{8} & \hl Registers & \hl \textbf{0.933} & \hl \textbf{0.462} & \hl \textbf{0.942} & \hl \textbf{0.898} & \hl \textbf{0.944} & \hl \textbf{0.348} & \hl \textbf{0.961} & \hl \textbf{0.711} & \hl \textbf{0.968} & \hl \textbf{0.312} & \hl 0.986 & \hl \textbf{0.652} \\
\hline
&  & CLS & 0.585 & 0.777 & 0.644 & 0.985 & 0.779 & 0.547 & 0.887 & 0.829 & 0.851 & 0.535 & 0.973 & 0.825 \\
\multirow{-2}{*}{In-house} & \multirow{-2}{*}{8} & \hl Registers & \hl \textbf{0.928} & \hl \textbf{0.529} & \hl \textbf{0.941} & \hl \textbf{0.895} & \hl \textbf{0.946} & \hl \textbf{0.384} & \hl \textbf{0.922} & \hl \textbf{0.678} & \hl \textbf{0.955} & \hl \textbf{0.415} & \hl \textbf{0.982} & \hl \textbf{0.717} \\
\hline
  &  & CLS & 0.808 & 0.554 & 0.869 & 0.909 & 0.850 & 0.423 & 0.885 & 0.703 & 0.892 & 0.398 & 0.970 & 0.741 \\
\multirow{-2}{*}{GenBio-PathFM} & \multirow{-2}{*}{4} & \hl Registers & \hl \textbf{0.913} & \hl \textbf{0.474} & \hl \textbf{0.917} & \hl \textbf{0.826} & \hl \textbf{0.916} & \hl \textbf{0.404} & \hl \textbf{0.921} & \hl \textbf{0.632} & \hl \textbf{0.939} & \hl \textbf{0.383} & \hl \textbf{0.984} & \hl \textbf{0.693} \\
\hline
  &  & CLS & 0.796 & 0.496 & \textbf{0.724} & 0.910 & 0.852 & 0.396 & \textbf{0.829} & 0.732 & 0.892 & 0.377 & \textbf{0.908} & 0.731 \\
\multirow{-2}{*}{Virchow2} & \multirow{-2}{*}{4} & \hl Registers & \hl \textbf{0.938} & \hl \textbf{0.394} & \hl 0.420 & \hl \textbf{0.712} & \hl \textbf{0.952} & \hl \textbf{0.340} & \hl 0.549 & \hl \textbf{0.598} & \hl \textbf{0.967} & \hl \textbf{0.290} & \hl 0.625 & \hl \textbf{0.608} \\
\hline
  &  & CLS & 0.707 & 0.608 & 0.923 & 0.949 & 0.846 & 0.412 & 0.945 & 0.733 & 0.819 & 0.482 & \textbf{0.926} & 0.782 \\
\multirow{-2}{*}{H-optimus-0} & \multirow{-2}{*}{4} & \hl Registers & \hl \textbf{0.928} & \hl \textbf{0.370} & \hl \textbf{0.959} & \hl \textbf{0.818} & \hl \textbf{0.944} & \hl \textbf{0.268} & \hl \textbf{0.958} & \hl \textbf{0.623} & \hl \textbf{0.915} & \hl \textbf{0.366} & \hl 0.877 & \hl \textbf{0.669} \\
\hline
  &  & CLS & 0.706 & 2.109 & 0.022 & 0.994 & 0.650 & 0.757 & 0.376 & 0.925 & 0.638 & 0.759 & 0.385 & 0.960 \\
\multirow{-2}{*}{Hibou-L} & \multirow{-2}{*}{4} & \hl Registers & \hl \textbf{0.903} & \hl \textbf{0.750} & \hl \textbf{0.430} & \hl \textbf{0.962} & \hl \textbf{0.923} & \hl \textbf{0.519} & \hl \textbf{0.822} & \hl \textbf{0.843} & \hl \textbf{0.947} & \hl \textbf{0.459} & \hl \textbf{0.963} & \hl \textbf{0.848} \\
\end{tabular}%
}
\caption{\textbf{Class token and registers under a scanner shift:} each value is the mean over all scanner pairs of the dataset. \#Reg.: number of register tokens. cos: paired cosine; drift: relative drift; R@1: cross-scanner retrieval; mix: $k$-NN mixing (0.5 = fully mixed). Shaded: registers. Bold: the better of the two tokens within each model.}

\label{tab:scanner}
\end{table*}

\subsection{Analysis of acquisition shift}

\paragraph{Registers under a scanner shift.}
Rescanning a slide on another device does not change the tissue, so its embedding should not change either; any change comes from the scanner. As predicted in Sec.~\ref{sec:dcac}, the class token moves with the scanner, whereas the register mean is more stable on paired cosine, relative drift and $k$-NN mixing, for every model and dataset, and retrieves the same tile more often in most cases (Table~\ref{tab:scanner}). On the lymphoma cohort, for example, the paired cosine of UNI2-h rises from 0.596 to 0.933.

\begin{figure*}[!h]
\centering
\includegraphics[width=0.95\linewidth]{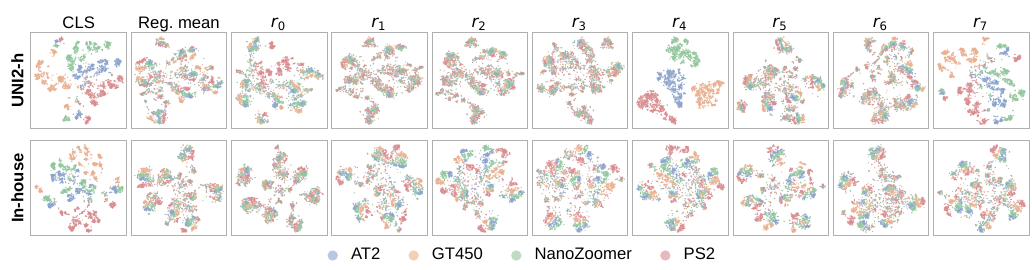}
\caption{\textbf{t-SNE of tokens under a scanner shift.} The same lymphoma tiles are scanned on four devices and colored by scanner. The class token separates the scanners, whereas the register mean mixes them; single registers differ, \eg, $r_4$ of UNI2-h separates the scanners, acting as a sink for the acquisition offset.}

\label{fig:tsne_registers}
\end{figure*}

\paragraph{Per-register analysis.}
To see whether a token follows the scanner or the tissue, and whether the register mean hides differences between registers, we plot the same lymphoma tiles scanned on four devices with t-SNE (Fig.~\ref{fig:tsne_registers}) and measure each register separately (Table~\ref{tab:registers}). In the class token, tiles group by scanner, so the same tissue appears in different places; in the register mean, the scanners mix within each cluster, so tiles group by tissue. Single registers differ strongly. Most mix the scanners better than the class token, but a few behave like device detectors: in UNI2-h, $r_4$ splits the tiles into one cluster per scanner ($k$-NN mixing 0.918--0.998) and rarely retrieves the same image across scanners (R@1 0.042--0.280), whereas $r_1$--$r_3$ mix the scanners better than the register mean (Appendix Table~\ref{tab:registers_full} gives all six models). This is consistent with Sec.~\ref{sec:dcac}: the class token keeps the acquisition offset, and the registers differentiate. It also shows why registers have to be selected rather than used blindly, which motivates register attention.

\begin{table*}[!h]
\centering
\def\hl{\cellcolor{cvprblue!18}}
\vspace{-0.2cm}
\tablestyle{4pt}{1.08}
\begin{tabular}{lcl|cc|cccccccc}
Model & \#Reg. & Data & CLS & Registers & $r_0$ & $r_1$ & $r_2$ & $r_3$ & $r_4$ & $r_5$ & $r_6$ & $r_7$ \\
\shline
\multirow{3}{*}{UNI2-h} & \multirow{3}{*}{8} & Lymphoma & 0.988 & 0.898 & 0.909 & 0.786 & 0.822 & \textbf{0.785} & \hl 0.998 & 0.853 & 0.827 & 0.986 \\
 &  & PLISM & 0.825 & 0.711 & 0.692 & \textbf{0.591} & 0.622 & 0.596 & \hl 0.925 & 0.656 & 0.646 & \hl 0.846 \\
 &  & SCORPION & 0.799 & 0.652 & 0.753 & 0.612 & 0.635 & 0.613 & \hl 0.918 & 0.628 & \textbf{0.605} & \hl 0.823 \\
\hline
\multirow{3}{*}{In-house} & \multirow{3}{*}{8} & Lymphoma & 0.985 & 0.895 & \textbf{0.821} & 0.911 & 0.944 & 0.928 & 0.929 & 0.923 & 0.886 & 0.910 \\
 &  & PLISM & 0.829 & 0.678 & \textbf{0.634} & 0.714 & 0.736 & \hl 0.850 & 0.750 & 0.686 & 0.703 & 0.720 \\
 &  & SCORPION & 0.825 & 0.717 & \textbf{0.669} & 0.754 & 0.796 & \hl 0.838 & 0.797 & 0.752 & 0.724 & 0.816 \\
\end{tabular}
\caption{\textbf{Single registers under a scanner shift:} $k$-NN mixing $\downarrow$ (0.5: scanners fully mixed; 1: fully separated), mean over all scanner pairs of each dataset. Bold: best value in the row. Shaded: a register that separates the scanners more than the class token.}

\label{tab:registers}
\end{table*}

\paragraph{Registers under a stain shift.}
Staining is the other source of acquisition shift, and our analysis treats it as the same kind of offset as the scanner. To test whether the registers are also more robust to stain, we use PLISM, which stains the same tissue microarray under 13 H\&E conditions and lets us change the stain while keeping the scanner fixed (AT2). The register mean is again more stable than the class token in most cases (Table~\ref{tab:stain}), which is consistent with modelling scanner and stain with a single acquisition offset (Sec.~\ref{sec:dcac}).

\begin{table}[!t]
\centering
\def\hl{\cellcolor{cvprblue!12}}
\vspace{-0.2cm}
\tablestyle{3pt}{1.08}
\begin{tabular}{lcl|cccc}
Model & \#Reg. & Token & cos$\uparrow$ & drift$\downarrow$ & R@1$\uparrow$ & mix$\downarrow$ \\
\shline
  &  & CLS & 0.672 & 0.627 & 0.548 & 0.807 \\
\multirow{-2}{*}{UNI2-h} & \multirow{-2}{*}{8} & \hl Registers & \hl \textbf{0.915} & \hl \textbf{0.430} & \hl \textbf{0.661} & \hl \textbf{0.664} \\
\hline
  &  & CLS & 0.596 & 0.754 & 0.463 & 0.888 \\
\multirow{-2}{*}{In-house} & \multirow{-2}{*}{8} & \hl Registers & \hl \textbf{0.877} & \hl \textbf{0.593} & \hl \textbf{0.531} & \hl \textbf{0.789} \\
\hline
  &  & CLS & 0.794 & \textbf{0.497} & 0.573 & 0.673 \\
\multirow{-2}{*}{GenBio-PathFM} & \multirow{-2}{*}{4} & \hl Registers & \hl \textbf{0.862} & \hl 0.516 & \hl \textbf{0.621} & \hl \textbf{0.628} \\
\hline
  &  & CLS & 0.780 & 0.486 & \textbf{0.566} & 0.752 \\
\multirow{-2}{*}{Virchow2} & \multirow{-2}{*}{4} & \hl Registers & \hl \textbf{0.922} & \hl \textbf{0.443} & \hl 0.291 & \hl \textbf{0.611} \\
\hline
  &  & CLS & 0.676 & 0.598 & 0.568 & 0.778 \\
\multirow{-2}{*}{H-optimus-0} & \multirow{-2}{*}{4} & \hl Registers & \hl \textbf{0.859} & \hl \textbf{0.424} & \hl \textbf{0.593} & \hl \textbf{0.680} \\
\hline
  &  & CLS & 0.640 & 0.837 & 0.195 & 0.914 \\
\multirow{-2}{*}{Hibou-L} & \multirow{-2}{*}{4} & \hl Registers & \hl \textbf{0.892} & \hl \textbf{0.608} & \hl \textbf{0.423} & \hl \textbf{0.819} \\
\end{tabular}
\caption{\textbf{Class token and registers under a stain shift:} 13 H\&E conditions of PLISM on the same scanner (AT2), mean over all stain pairs. cos: paired cosine; drift: relative drift; R@1: cross-stain retrieval; mix: $k$-NN mixing. Shaded: registers. Bold: the better of the two tokens within each model.}
\label{tab:stain}
\end{table}

\begin{figure}[t]
\centering
\includegraphics[width=0.95\linewidth]{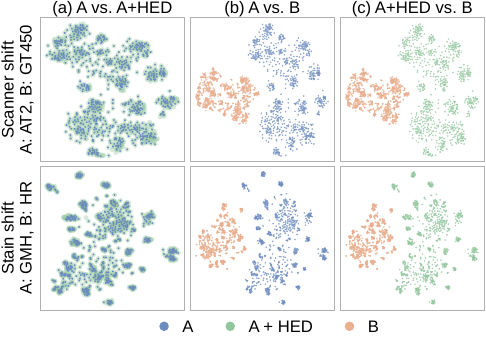}
 \vspace{-0.3cm}
\caption{\textbf{HED jitter under scanner and stain shifts:} t-SNE of Hibou-L's class token on the lymphoma cohort (top, scanner shift) and PLISM (bottom, stain shift). The jittered tiles stay as far from the other condition as the originals: (c) looks like (b).}
\label{fig:tsne_aug}
\end{figure}

\paragraph{Augmentation does not remove the acquisition shift.}
Stain and colour augmentation is the standard answer to differences between sites~\cite{tellez2019quantifying}, and some pathology foundation models pretrain with it for this purpose~\cite{kapse2026genbio,karasikov2025midnight,nechaev2024hibou}. To test whether augmentation closes the gap, we augment the images of one condition with colour jitter, HED stain jitter \rev{(HED-light)} or grayscale and compare them with the unaugmented images of another scanner or stain (Appendix \rev{\ref{sec:supp_aug}}). The models are nearly invariant to the augmentations themselves, yet the acquisition shift remains: no augmentation improves the paired cosine on average, and grayscale makes every metric worse. Fig.~\ref{fig:tsne_aug} shows this for Hibou-L: its HED-jittered tiles \rev{nearly} coincide with the original ones (a), yet they are as far from the same tiles under another scanner or stain as the originals are (b, c). Colour-based augmentation therefore has little effect on the acquisition shift, whereas switching from the class token to the register mean does far more (paired cosine 0.774 to 0.940 under the scanner shift and 0.733 to 0.904 under the stain shift).

\subsection{Downstream tasks under distribution shift}
\label{sec:exp2}

We next ask whether the tokens that are more invariant to the acquisition also transfer better to a downstream task whose test data come from another source. For every model and task we train the task's standard head on one type of token at a time, following the reference protocol of the task, and report the performance on the out-of-distribution test set with the metric of that protocol.

\paragraph{PANDA: Radboud $\rightarrow$ Karolinska.}
PANDA~\cite{bulten2022panda} asks a model to grade prostate biopsies by ISUP grade, a task that depends on the fine glandular patterns of the tissue. The biopsies come from two centres, Radboud University Medical Center and the Karolinska Institutet, which differ in scanner, laboratory and country. Following the cross-site protocol of Gustafsson and Rantalainen~\cite{gustafsson2024panda}, we therefore train an ABMIL~\cite{ilse2018abmil} classifier on Radboud alone and test it on Karolinska, a site it has never seen. Reading the class token, grading breaks down on the new site for several models, with a quadratic weighted kappa (QWK) as low as 0.171, whereas register attention stays between 0.785 and 0.849 for all six models (Table~\ref{tab:panda}). The largest gains appear where the class token transfers worst, such as Hibou-L (0.171 to 0.840) and Virchow2 (0.426 to 0.799). The stability of the registers under controlled acquisition shift thus carries over to a real clinical task across sites.

\begin{table}[!h]
\centering
\def\hl{\cellcolor{cvprblue!12}}
\vspace{-0.2cm}
\tablestyle{3pt}{1.05}
\begin{tabular}{l|ccc}
& Baseline & \multicolumn{2}{c}{Ours} \\
\cline{3-4}
Model & CLS & Single registers & Reg.\ attention \\
\shline
UNI2-h & 0.685 & 0.611--0.844 & \hl \textbf{0.849} \\
In-house & 0.632 & 0.605--0.798 & \hl \textbf{0.785} \\
GenBio-PathFM & 0.738 & \hl 0.741--0.799 & \hl \textbf{0.806} \\
Virchow2 & 0.426 & \hl 0.707--0.821 & \hl \textbf{0.799} \\
H-optimus-0 & 0.623 & \hl 0.800--0.830 & \hl \textbf{0.845} \\
Hibou-L & 0.171 & \hl 0.510--0.804 & \hl \textbf{0.840} \\
\end{tabular}
\caption{\textbf{PANDA ISUP grading across sites:} trained on Radboud and tested on Karolinska, which differ in scanner and laboratory. QWK $\uparrow$, mean over folds. Single registers: min--max. Bold: the higher of CLS and register attention. Shaded: higher than CLS (single registers: all higher).}
\label{tab:panda}
\end{table}

\paragraph{DLBCL cell of origin: internal $\rightarrow$ external consult cases and external labs.}
We predict the cell of origin of diffuse large B-cell lymphoma (GCB versus non-GCB), a subtype with prognostic value, from H\&E slides. We train CLAM-SB~\cite{lu2021clam} on in-house slides scanned on GT450 and Pramana scanners and test it on three cohorts with different acquisition: the external consult cases (GT450/Pramana) were \rev{prepared elsewhere} but scanned on the same scanners as the training slides, external lab 1 (AT2) has a different stain and a different scanner, and external lab 2 (GT450) has a different stain and was scanned at another laboratory. Register attention matches or exceeds the class token for most models on every cohort, and for all six on external lab 2 (Table~\ref{tab:coonew}); the largest gain is Hibou-L on the external consult cases (AUC 0.624 to 0.749). The registers therefore help whether \rev{only the tissue preparation} changes or the scanner or laboratory changes with it.

\begin{table*}[!h]
\centering
\def\hl{\cellcolor{cvprblue!12}}
\vspace{-0.2cm}
\tablestyle{3pt}{1.0}
\begin{tabular}{l|ccc|ccc|ccc}
 & \multicolumn{3}{c|}{External consult cases (GT450/Pramana)} & \multicolumn{3}{c|}{External lab 1 (AT2)} & \multicolumn{3}{c}{External lab 2 (GT450)} \\
 & Baseline & \multicolumn{2}{c|}{Ours} & Baseline & \multicolumn{2}{c|}{Ours} & Baseline & \multicolumn{2}{c}{Ours} \\
\cline{3-4} \cline{6-7} \cline{9-10}
Model & CLS & Single registers & Reg.\ attention & CLS & Single registers & Reg.\ attention & CLS & Single registers & Reg.\ attention \\
\shline
UNI2-h & 0.767 & 0.560--0.753 & \hl \textbf{0.798} & 0.675 & \hl 0.680--0.761 & \hl \textbf{0.682} & 0.659 & 0.654--0.717 & \hl \textbf{0.675} \\
In-house & 0.777 & 0.673--0.824 & \hl \textbf{0.829} & 0.684 & \hl 0.697--0.740 & \hl \textbf{0.733} & 0.705 & 0.671--0.760 & \hl \textbf{0.760} \\
GenBio-PathFM & 0.785 & 0.605--0.789 & \hl \textbf{0.789} & \textbf{0.645} & 0.628--0.703 & 0.630 & 0.604 & \hl 0.611--0.675 & \hl \textbf{0.629} \\
Virchow2 & \textbf{0.719} & 0.592--0.753 & 0.715 & 0.688 & 0.649--0.751 & \hl \textbf{0.729} & 0.675 & 0.664--0.707 & \hl \textbf{0.689} \\
H-optimus-0 & \textbf{0.761} & 0.692--0.751 & 0.743 & 0.652 & \hl 0.662--0.725 & \hl \textbf{0.712} & 0.675 & 0.641--0.707 & \hl \textbf{0.680} \\
Hibou-L & 0.624 & 0.573--0.740 & \hl \textbf{0.749} & 0.703 & \hl 0.705--0.733 & \hl \textbf{0.738} & 0.705 & 0.684--0.717 & \hl \textbf{0.712} \\
\end{tabular}
\caption{\textbf{DLBCL cell of origin across cohorts:} trained on in-house slides and tested on cohorts with \rev{outside histology} (external consult cases), a different stain and scanner (external lab 1), or a different stain and laboratory (external lab 2). AUC $\uparrow$. Single registers: min--max. Bold: the higher of CLS and register attention. Shaded: higher than CLS (single registers: all higher).}
\label{tab:coonew}
\end{table*}

\begin{table*}[!h]
\centering
\def\hl{\cellcolor{cvprblue!12}}
\vspace{-0.2cm}
\tablestyle{4pt}{1.05}
\begin{tabular}{l|ccc|ccc}
 & \multicolumn{3}{c|}{CPTAC-COAD} & \multicolumn{3}{c}{SurGen} \\
 & Baseline & \multicolumn{2}{c|}{Ours} & Baseline & \multicolumn{2}{c}{Ours} \\
\cline{3-4} \cline{6-7}
Model & CLS & Single registers & Reg.\ attention & CLS & Single registers & Reg.\ attention \\
\shline
UNI2-h & 0.767 & 0.630--0.840 & \hl \textbf{0.835} & 0.797 & 0.704--0.821 & \hl \textbf{0.815} \\
In-house & \textbf{0.739} & 0.592--0.736 & 0.701 & 0.776 & 0.759--0.800 & \hl \textbf{0.781} \\
GenBio-PathFM & 0.806 & 0.768--0.819 & \hl \textbf{0.808} & 0.791 & 0.776--0.804 & \hl \textbf{0.806} \\
Virchow2 & 0.833 & 0.824--0.847 & \hl \textbf{0.844} & \textbf{0.786} & 0.708--0.803 & 0.779 \\
H-optimus-0 & 0.669 & \hl 0.761--0.816 & \hl \textbf{0.818} & 0.775 & \hl 0.803--0.816 & \hl \textbf{0.810} \\
Hibou-L & 0.659 & \hl 0.697--0.785 & \hl \textbf{0.764} & 0.696 & 0.677--0.815 & \hl \textbf{0.826} \\
\end{tabular}
\caption{\textbf{BRAF mutation prediction across institutions:} trained on TCGA and tested on slides from other institutions, CPTAC-COAD and SurGen (OOD). AUC $\uparrow$. Single registers: min--max. Bold: the higher of CLS and register attention. Shaded: higher than CLS (single registers: all higher).}
\label{tab:braf}
\end{table*}

\begin{table*}[!h]
\centering
\def\hl{\cellcolor{cvprblue!12}}
\vspace{-0.2cm}
\tablestyle{4pt}{1.05}
\begin{tabular}{l|ccc|ccc}
 & \multicolumn{3}{c|}{Balanced accuracy $\uparrow$} & \multicolumn{3}{c}{AUC $\uparrow$} \\
 & Baseline & \multicolumn{2}{c|}{Ours} & Baseline & \multicolumn{2}{c}{Ours} \\
\cline{3-4} \cline{6-7}
Model & CLS & Single registers & Reg.\ attention & CLS & Single registers & Reg.\ attention \\
\shline
UNI2-h & \textbf{0.774} & 0.620--0.751 & 0.722 & 0.859 & 0.818--0.870 & \hl \textbf{0.865} \\
In-house & 0.702 & 0.661--0.726 & \hl \textbf{0.711} & 0.802 & 0.767--0.816 & \hl \textbf{0.803} \\
GenBio-PathFM & 0.650 & 0.629--0.773 & \hl \textbf{0.768} & 0.852 & 0.806--0.893 & \hl \textbf{0.875} \\
Virchow2 & 0.659 & 0.624--0.693 & \hl \textbf{0.687} & \textbf{0.758} & 0.713--0.767 & 0.754 \\
H-optimus-0 & 0.767 & 0.745--0.775 & \hl \textbf{0.776} & 0.859 & 0.850--0.862 & \hl \textbf{0.869} \\
Hibou-L & 0.643 & 0.593--0.680 & \hl \textbf{0.681} & 0.731 & \hl 0.754--0.770 & \hl \textbf{0.795} \\
\end{tabular}
\caption{\textbf{Mitotic figure classification across scanners:} MIDOG++ breast, trained on Hamamatsu XR and S360 and tested on a different scanner, Aperio CS2 (OOD). Single registers: min--max. Bold: the higher of CLS and register attention. Shaded: higher than CLS (single registers: all higher).}
\label{tab:midog}
\end{table*}

\begin{table}[!h]
\centering
\def\hl{\cellcolor{cvprblue!12}}
\vspace{-0.2cm}
\tablestyle{3pt}{1.05}
\begin{tabular}{l|ccc}
& Baseline & \multicolumn{2}{c}{Ours} \\
\cline{3-4}
Model & CLS & Single registers & Reg.\ attention \\
\shline
UNI2-h & 0.915 & \hl 0.974--0.994 & \hl \textbf{0.995} \\
In-house & 0.752 & \hl 0.851--0.968 & \hl \textbf{0.866} \\
GenBio-PathFM & 0.940 & 0.938--0.967 & \hl \textbf{0.955} \\
Virchow2 & \textbf{0.906} & 0.874--0.926 & 0.883 \\
H-optimus-0 & 0.820 & \hl 0.918--0.944 & \hl \textbf{0.926} \\
Hibou-L & 0.833 & \hl 0.892--0.985 & \hl \textbf{0.985} \\
\end{tabular}
\caption{\textbf{Tissue classification across colour processing:} CRC-100K, trained on Macenko-normalised tiles and tested on the same cohort without colour normalisation (OOD). Balanced accuracy $\uparrow$. Single registers: min--max. Bold: the higher of CLS and register attention. Shaded: higher than CLS (single registers: all higher).}
\label{tab:crc}
\end{table}

\latespacing
\paragraph{BRAF mutation: TCGA $\rightarrow$ CPTAC and SurGen.}
We predict the BRAF mutation status of colorectal cancer patients from H\&E slides, training CLAM-SB~\cite{lu2021clam} on TCGA with the code of Raju~\cite{raju2026cit}. Testing is on two external cohorts, CPTAC-COAD and SurGen~\cite{myles2025surgen}, whose slides come from other institutions than the training data. Register attention scores higher than the class token for five of the six models on each cohort (Table~\ref{tab:braf}), with the largest gains for H-optimus-0 on CPTAC-COAD (AUC 0.669 to 0.818) and Hibou-L on SurGen (0.696 to 0.826). The registers therefore also transfer better when a genetic label has to be predicted across institutions.

\paragraph{MIDOG++: Hamamatsu $\rightarrow$ Aperio.}
We classify annotated cells in human breast cancer slides as mitotic figures or hard negatives, using MIDOG++~\cite{aubreville2023midogpp}. All slides come from one laboratory and were digitised on three scanners, so holding out one scanner changes the device while keeping the laboratory and staining fixed. We train a linear probe on the two Hamamatsu scanners and test it on the Aperio slides. Register attention scores higher than the class token for five of the six models, on both balanced accuracy and AUC (Table~\ref{tab:midog}), with the largest gains for GenBio-PathFM (balanced accuracy 0.650 to 0.768) and Hibou-L (AUC 0.731 to 0.795). Even when the scanner is the only change, reading the registers therefore transfers better than reading the class token.

\begin{figure*}[!h]
  \centering
  \includegraphics[width=1.0\textwidth]{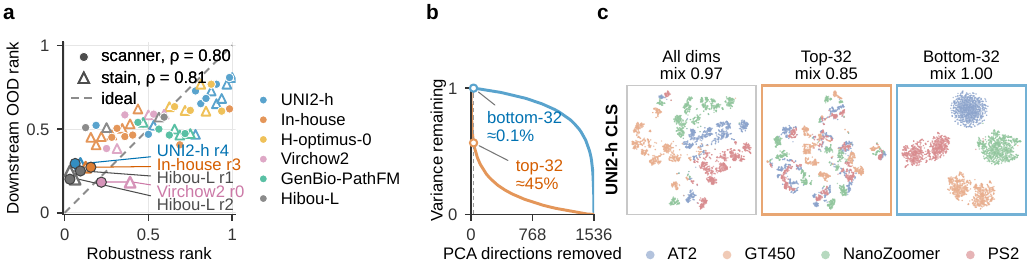}%
    \vspace{-0.4cm}
    \caption{\textbf{Acquisition bias and OOD performance:} (a) Each point is one register; x-axis: its rank by Robustness Index on PLISM (circles: scanner; triangles: stain); y-axis: its rank by OOD performance averaged over the downstream tasks; 1 is best on both axes. Registers with less acquisition bias perform better downstream.  (b, c) UNI2-h class token on the lymphoma cohort, split by principal components: variance remaining as directions are removed (b), and t-SNE coloured by scanner (c). In the high-variance directions, the core content is the tissue; in the low-variance directions, it is the acquisition bias.}
  \label{fig:disc}
\vspace{26pt}
\end{figure*}

\paragraph{CRC-100K: colour-normalised $\rightarrow$ raw.}
We classify colorectal tissue tiles into nine tissue types with NCT-CRC-HE-100K~\cite{kather2019crc}, using the official linear-probe code of UNI~\cite{chen2024uni}. The dataset is released both Macenko-normalised and without colour normalisation, so training on the normalised tiles and testing on the raw ones changes only the colour of the same tissue. Register attention scores higher than the class token for five of the six models (Table~\ref{tab:crc}), with the largest gains where the class token transfers worst: Hibou-L (balanced accuracy 0.833 to 0.985) and the in-house model (0.752 to 0.866). The registers therefore also transfer better under a pure colour shift.

\discussionspacing
\section{Discussion}
\label{sec:discussion}

\paragraph{OOD performance and acquisition bias.}
To test whether acquisition bias is linked to downstream performance, we compare the two across the 32 single registers of the six foundation models. We measure bias on PLISM with the Robustness Index~\cite{komen2025pathorob}, which tells whether tiles in the feature space of a register group by tissue (high) or by scanner or stain (low; definition in Appendix~\ref{sec:metrics}). Registers with a higher Robustness Index achieve a better OOD rank averaged over the downstream tasks (Spearman $\rho = 0.80$ for the scanner and $0.81$ for the stain, $p < 10^{-6}$, Fig.~\ref{fig:disc}a). Registers that perform poorly, such as $r_4$ of UNI2-h, mainly encode the scanner rather than the tissue. Acquisition bias is therefore closely related to OOD performance.

\paragraph{Location of the acquisition bias.}
To find where the acquisition bias resides, we split the UNI2-h class token of the same lymphoma tiles, imaged on four scanners, by principal components (Fig.~\ref{fig:disc}b,c). The 32 directions with the smallest variance hold only about 0.1\% of the total variance, yet they alone separate the four scanners completely ($k$-NN mixing 1.00). The 32 directions with the largest variance hold about 45\% of the total variance, separate the scanners less and retain more of the tissue ($k$-NN mixing 0.85). This is consistent with the analysis in Sec.~\ref{sec:dcac}: the acquisition bias acts as a uniform shift across all tissue, which falls in the low-variance directions.

\paragraph{Can a scanner-specific register be put to use?}\looseness=1
Our analysis shows that some models differentiate registers that specialise in acquisition. On the cohort imaged on four scanners, UNI2-h $r_{4}$ separates the scanners completely ($k$-NN mixing 0.998). Its variation comes mainly from the scanner, and it barely recognises the tissue: given a tile from one scanner, the most similar tile on another scanner is the same tissue only 4\% of the time, against 81--96\% for the other registers. This matches the differentiation described in Sec.~\ref{sec:dcac}: since no loss is applied to the registers, a few of them become sinks for the acquisition offset. We therefore tested whether such a register can help to correct the bias, using linear probes in two preliminary experiments. Adding $r_{4}$ to the class token as a scanner cue lowers OOD performance (by 0.037--0.081 on BRAF, cell of origin and MIDOG), and using $r_{4}$ to subtract the scanner information from the class token does not meaningfully improve OOD performance. Using such registers during training to remove acquisition bias is a direction for future work.

\section{Conclusion}
\label{sec:conclusion}

\looseness=1 Pathology foundation models degrade when slides come from a different scanner, stain or laboratory. Their registers have so far been treated as a sink for artefacts and discarded. We showed that they are worth more: since no loss constrains them, they differentiate, and most of them are more robust to the acquisition while retaining rich tissue information. Since some registers are outliers, register attention selects the reliable ones to form a robust tile representation for out-of-distribution tasks, without changing the foundation model. In pathology foundation models, registers are more valuable than we think.

{
    \small
    \bibliographystyle{ieeenat_fullname}
    \bibliography{main}
}

\clearpage
\maketitlesupplementary
\appendix

\section{Additional Experiment}
\paragraph{In-distribution \vs out-of-distribution performance on DLBCL cell of origin.}
To measure how much performance drops from in distribution to out of distribution, we also evaluate the cell-of-origin models of Table~\ref{tab:coonew} on two in-distribution sets: held-out test slides from the training cohort and the internal held-out test set of in-house slides outside it, and compare them with the mean AUC over the three OOD sets (Table~\ref{tab:coonew_idood}). Both the class token and register attention lose accuracy out of distribution, but register attention loses less: for UNI2-h and the in-house model, the AUC of the class token drops by 0.121--0.185, that of register attention by only 0.067--0.156. The registers therefore reduce the loss caused by the shift.

\begin{table}[!h]
\centering
\vspace{-0.2cm}
\tablestyle{3pt}{1.0}
\begin{tabular}{ll|cc|c|cc}
 & & \multicolumn{2}{c|}{ID} & OOD & \multicolumn{2}{c}{Drop $\downarrow$} \\
Model & Token & Int. & Held & mean & Int. & Held \\
\shline
\multirow{2}{*}{UNI2-h} & CLS & \textbf{0.885} & \textbf{0.821} & 0.700 & 0.185 & 0.121 \\
 & Reg.\ attn. & 0.874 & 0.817 & \textbf{0.718} & \textbf{0.156} & \textbf{0.099} \\
\hline
\multirow{2}{*}{In-house} & CLS & 0.893 & \textbf{0.867} & 0.722 & 0.171 & 0.145 \\
 & Reg.\ attn. & \textbf{0.921} & 0.841 & \textbf{0.774} & \textbf{0.147} & \textbf{0.067} \\
\end{tabular}
\caption{\textbf{DLBCL cell of origin, in distribution (ID) \vs out of distribution (OOD):} AUC of the cell-of-origin models. Int.: held-out test slides from the training cohort; Held: internal held-out test set (in-house slides outside the training cohort); OOD mean: mean over the external consult cases, external lab 1 and external lab 2. Drop: ID minus OOD mean. Bold: the better of the two tokens.}

\label{tab:coonew_idood}
\end{table}

\paragraph{Analysis of the patch mean}
\label{app:patch}
Our goal is not to find the best tile feature, but to show that the registers, which are routinely discarded, carry valuable information. The patch mean, in contrast, is already widely used, either alone or concatenated with the class token, so it is a natural reference rather than a competitor. We place the registers next to it and the class token (Table~\ref{tab:patch}). Under the scanner shift, both the patch mean and the registers are less affected than the class token, consistent with the analysis in Sec.~\ref{sec:dcac}. Downstream on PANDA, register attention even scores higher than the patch mean for most models. The registers therefore deserve the same attention as the tile features already in use, rather than being thrown away.

\begin{table}[!h]
\centering
\tablestyle{3pt}{1.02}
\resizebox{\linewidth}{!}{%
\begin{tabular}{ll|ccc|c}
& & \multicolumn{3}{c|}{Scanner shift, mix$\downarrow$} & PANDA \\
Model & Token & Lymphoma & PLISM & SCORPION & QWK$\uparrow$ \\
\shline
\multirow{3}{*}{UNI2-h} & CLS & 0.988 & 0.825 & 0.799 & 0.685 \\
 & Patch mean & \textbf{0.661} & \textbf{0.534} & \textbf{0.544} & 0.815 \\
 & Registers & 0.898 & 0.711 & 0.652 & \textbf{0.849} \\
\hline
\multirow{3}{*}{In-house} & CLS & 0.985 & 0.829 & 0.825 & 0.632 \\
 & Patch mean & \textbf{0.789} & \textbf{0.601} & \textbf{0.613} & \textbf{0.794} \\
 & Registers & 0.895 & 0.678 & 0.717 & 0.785 \\
\hline
\multirow{3}{*}{GenBio-PathFM} & CLS & 0.909 & 0.703 & 0.741 & 0.738 \\
 & Patch mean & \textbf{0.809} & \textbf{0.595} & \textbf{0.650} & 0.741 \\
 & Registers & 0.826 & 0.632 & 0.693 & \textbf{0.806} \\
\hline
\multirow{3}{*}{Virchow2} & CLS & 0.910 & 0.732 & 0.731 & 0.426 \\
 & Patch mean & \textbf{0.697} & \textbf{0.596} & \textbf{0.595} & 0.798 \\
 & Registers & 0.712 & 0.598 & 0.608 & \textbf{0.799} \\
\hline
\multirow{3}{*}{H-optimus-0} & CLS & 0.949 & 0.733 & 0.782 & 0.623 \\
 & Patch mean & \textbf{0.754} & \textbf{0.586} & \textbf{0.653} & 0.825 \\
 & Registers & 0.818 & 0.623 & 0.669 & \textbf{0.845} \\
\hline
\multirow{3}{*}{Hibou-L} & CLS & 0.994 & 0.925 & 0.960 & 0.171 \\
 & Patch mean & \textbf{0.962} & \textbf{0.821} & 0.902 & 0.756 \\
 & Registers & \textbf{0.962} & 0.843 & \textbf{0.848} & \textbf{0.840} \\
\end{tabular}%
}
\caption{\textbf{Patch mean, class token and registers:} scanner shift ($k$-NN mixing $\downarrow$, mean over all scanner pairs; Registers: register mean) and PANDA (QWK $\uparrow$, trained on Radboud and tested on Karolinska; Registers: register attention). Bold: the best token of each model in each column.}

\label{tab:patch}
\end{table}

\paragraph{Ablations of register attention.}
To check how sensitive register attention is to its design, we change one factor at a time from the default configuration and report the OOD score of each task averaged over the six foundation models (Table~\ref{tab:ablation}). The width of the score network barely matters, and a fixed mixing weight works better than a learned one on most tasks, so we keep $\lambda$ fixed; the default $\lambda$ is best on BRAF and cell of origin. For the MIL tasks, a smaller learning rate of the downstream model further improves PANDA. Register attention is thus robust to its main design choices.

\begin{table}[!t]
\centering
\vspace{-0.2cm}
\tablestyle{3pt}{1.0}
\begin{tabular}{l|ccccc}
Variant & PANDA & BRAF & COO & MIDOG & CRC \\
\shline
\multicolumn{6}{l}{\textit{Mixing weight $\lambda$}} \\
\quad 0.75 (default) & 0.788 & \textbf{0.799} & \textbf{0.722} & 0.721 & 0.935 \\
\quad 0.9 & 0.790 & 0.794 & 0.711 & 0.733 & \textbf{0.947} \\
\quad 0.95 & \textbf{0.793} & 0.795 & 0.707 & 0.754 & 0.947 \\
\quad 1 & 0.792 & 0.789 & 0.705 & \textbf{0.775} & 0.946 \\
\hline
\multicolumn{6}{l}{\textit{Score network width}} \\
\quad 128 & 0.780 & 0.796 & 0.710 & 0.716 & 0.937 \\
\quad 256 & 0.788 & 0.794 & 0.715 & \textbf{0.726} & \textbf{0.939} \\
\quad 512 (default) & \textbf{0.788} & \textbf{0.799} & \textbf{0.722} & 0.721 & 0.935 \\
\hline
\multicolumn{6}{l}{\textit{Mixing weight}} \\
\quad fixed $\lambda$ (default) & \textbf{0.788} & \textbf{0.799} & \textbf{0.722} & \textbf{0.721} & 0.935 \\
\quad learnable $\lambda$ & 0.749 & 0.784 & 0.719 & 0.680 & \textbf{0.939} \\
\hline
\multicolumn{6}{l}{\textit{Head learning rate (multiple of the default)}} \\
\quad default rate & $1\!\times\!10^{-4}$ & $1\!\times\!10^{-4}$ & $5\!\times\!10^{-6}$ & -- & -- \\
\quad $\times$0.25 & \textbf{0.821} & 0.792 & 0.676 & -- & -- \\
\quad $\times$0.5 & 0.806 & \textbf{0.800} & 0.695 & -- & -- \\
\quad $\times$1 & 0.788 & 0.799 & \textbf{0.722} & 0.721 & 0.935 \\
\quad $\times$2 & 0.751 & 0.792 & 0.699 & -- & -- \\
\quad $\times$4 & 0.711 & 0.795 & 0.693 & -- & -- \\
\end{tabular}
\caption{\textbf{Ablations of register attention:} one factor at a time from the default configuration; OOD score averaged over the six foundation models (PANDA: QWK; BRAF and COO: AUC; MIDOG: mean of balanced accuracy and AUC; CRC: balanced accuracy). $\lambda = 1$ is the plain register mean. Learning rate: multiple of the official rate of each task, MIL tasks only. Bold: best within each block.}
\label{tab:ablation}
\end{table}

\section{How the acquisition shift enters the tokens: derivations}
\label{app:dcac}

All derivations are for one layer and one attention head with the attention weights held fixed, i.e.\ to first order.

The $N$ patch tokens of a tile are $p_1,\dots,p_N\in\mathbb R^D$. Define
\begin{equation}
  \bar p=\frac1N\sum_{j=1}^{N}p_j,\qquad \tilde p_j=p_j-\bar p ,
  \label{eq:app_def}
\end{equation}
so that, by definition,
\begin{equation}
  \sum_{j=1}^{N}\tilde p_j=\sum_{j=1}^{N}p_j-N\bar p=0 .
  \label{eq:app_acsum}
\end{equation}
Acquisition condition $s$ (scanner, staining, site) adds the same offset $\delta_s$ to every patch. With $\bar t$ the tissue mean,
\begin{equation}
  p^{(s)}_j=\bar t+\delta_s+\tilde p_j ,\qquad \bar p^{(s)}=\bar t+\delta_s ,\qquad \tilde p^{(s)}_j=\tilde p_j .
  \label{eq:app_model}
\end{equation}
For the read-out \eqref{eq:readout}, let the attention weights of a global token on the patches be $w_j\ge0$, $\sum_j w_j=1$, and
\begin{equation}
  d_j=w_j-\frac1N ,\qquad \sum_{j=1}^{N}d_j=\sum_{j=1}^{N}w_j-1=0 .
  \label{eq:app_dev}
\end{equation}
By \eqref{eq:app_model}, \eqref{eq:app_dev} and \eqref{eq:app_acsum},
\begin{equation}
\begin{aligned}
  \sum_{j}w_j\,p^{(s)}_j
  &=\Big(\sum_{j}w_j\Big)(\bar t+\delta_s)+\sum_{j}w_j\,\tilde p_j\\
  &=\bar t+\delta_s+\frac1N\sum_{j}\tilde p_j+\sum_{j}d_j\,\tilde p_j\\
  &=\bar t+\delta_s+\sum_{j}d_j\,\tilde p_j .
\end{aligned}
\label{eq:app_readout}
\end{equation}
For the class token \eqref{eq:dino_diff}--\eqref{eq:cls_shift}, the DINO loss is
\begin{equation}
\begin{aligned}
  \mathcal L_{\text{DINO}}&=-\sum_k P^{t}_k(u')\log P^{s}_k(u),\\
  P^{s}(u)&=\operatorname{softmax}\big(h(y_{\text{cls}}(u))/\tau\big),
\end{aligned}
  \label{eq:app_dino}
\end{equation}
minimised at $P^{s}(u)=P^{t}(u')$. Assuming that late in training the teacher is close to the student and that the head $h$ is locally invertible, minimising \eqref{eq:app_dino} approximately requires
\begin{equation}
  y_{\text{cls}}(u)\approx y_{\text{cls}}(u') .
  \label{eq:app_consist}
\end{equation}
The crops $u,u'$ come from the same image and scan: $\delta_s$ is shared, the tissue mean and the AC differ. We split the tissue mean of each crop into the average tissue of the whole image and a crop-specific part,
\begin{equation}
  \bar t_u=\bar t_I+e_u ,\qquad \bar t_{u'}=\bar t_I+e_{u'} .
  \label{eq:app_split}
\end{equation}
By \eqref{eq:app_readout} and \eqref{eq:app_split},
\begin{equation}
\begin{aligned}
  y_{\text{cls}}(u)&=\bar t_I+e_u+\delta_s+\sum_j d_j\,\tilde p^{\,u}_j ,\\
  y_{\text{cls}}(u')&=\bar t_I+e_{u'}+\delta_s+\sum_j d_j\,\tilde p^{\,u'}_j ,\\
  y_{\text{cls}}(u)-y_{\text{cls}}(u')&=\big(e_u-e_{u'}\big)+\sum_j d_j\big(\tilde p^{\,u}_j-\tilde p^{\,u'}_j\big).
\end{aligned}
\label{eq:app_diff}
\end{equation}
The right-hand side of \eqref{eq:app_diff} contains neither $\bar t_I$ nor $\delta_s$, hence
\begin{equation}
  \frac{\partial}{\partial\delta_s}\big[y_{\text{cls}}(u)-y_{\text{cls}}(u')\big]=
  \frac{\partial}{\partial\bar t_I}\big[y_{\text{cls}}(u)-y_{\text{cls}}(u')\big]=0 .
  \label{eq:app_nograd}
\end{equation}
Under \eqref{eq:app_consist} the loss depends only on the difference of the two crops, so its gradient with respect to $\bar t_I$ and $\delta_s$ vanishes: DINO neither removes nor changes the shared tissue or the acquisition offset.
For \eqref{eq:app_diff} to vanish, the AC term and the crop-specific part $e_u$ must be removed by the layers that follow the read-out, since the read-out \eqref{eq:app_readout} itself passes $\bar t_u$ in full. Since $\bar t_I$ and $\delta_s$ cancel in the difference, the loss has no effect on them. Hence the output of the class token satisfies
\begin{equation}
  y_{\text{cls}}\approx\bar t_I+\delta_s .
  \label{eq:app_cls}
\end{equation}
For the same tissue under acquisition conditions $s$ and $s'$, by \eqref{eq:app_cls},
\begin{equation}
\begin{aligned}
  y^{(s)}_{\text{cls}}&\approx\bar t_I+\delta_s ,\\
  y^{(s')}_{\text{cls}}&\approx\bar t_I+\delta_{s'} ,\\
  \Delta y_{\text{cls}}=y^{(s')}_{\text{cls}}-y^{(s)}_{\text{cls}}&\approx\delta_{s'}-\delta_s .
\end{aligned}
\label{eq:app_shift}
\end{equation}
The tissue is the same, $\bar t_I$ cancels, and the movement of the class token comes entirely from the difference of the acquisition offsets.
For the patch tokens \eqref{eq:patch}, iBOT is a prediction of local features: at a masked position $j$ the student predicts the teacher's patch token at that position. Schematically,
\begin{equation}
  \mathcal L_{\text{iBOT}}\;\sim\;\sum_{j\in\mathcal M}\big\|\hat p_j-p_j\big\|^2,\qquad
  \hat p_j=f_{\text{student}}\big(\{p_k\}_{k\notin\mathcal M}\big)_j ,
  \label{eq:app_ibot}
\end{equation}
where $\mathcal M$ is the set of masked positions and $\hat p_j$ the student's prediction at $j$ (the actual loss is a cross-entropy between prototype distributions; \eqref{eq:app_ibot} only shows the structure ``predict $p_j$''). By \eqref{eq:app_model} the target is
\begin{equation}
  p_j=\bar t+\delta_s+\tilde p_j ,
  \label{eq:app_patch}
\end{equation}
which contains both the DC and the AC of position $j$; predicting it requires the patch tokens to encode both.
For the register gradient \eqref{eq:reg_grad}: registers appear in no loss term; their gradient comes only from the tokens $q$ that read them ($N$ patches and the class token). By the chain rule,
\begin{equation}
  \frac{\partial\mathcal L}{\partial y_r}=\sum_{q}\Big(\frac{\partial y_q}{\partial y_r}\Big)^{\!\top}g_q ,\qquad g_q=\frac{\partial\mathcal L}{\partial y_q}.
  \label{eq:app_chain}
\end{equation}
Keeping only the value path, token $q$ reads $y_r$ as $a_{q\to r}W^Vy_r$, so
\begin{equation}
  \frac{\partial y_q}{\partial y_r}\approx a_{q\to r}W^V .
  \label{eq:app_value}
\end{equation}
Substituting into \eqref{eq:app_chain} and splitting $q$ into patches and the class token gives Eq.~\eqref{eq:reg_grad}:
\begin{equation}
  \frac{\partial\mathcal L}{\partial y_r}\approx
  \sum_{j=1}^{N}a_{j\to r}(W^V)^{\top}g_j+a_{\text{cls}\to r}(W^V)^{\top}g_{\text{cls}} ,
  \label{eq:app_reggrad}
\end{equation}
where $g_j$ comes from iBOT and $g_{\text{cls}}$ from DINO. The key and residual paths are omitted.

\section{Datasets}
\label{sec:datasets}

We use three datasets in which the same tissue is imaged under conditions that differ in a single
acquisition factor: a multi-scanner lymphoma cohort and two public benchmarks, PLISM~\cite{ochi2024plism}
and SCORPION~\cite{scorpion2025}.

\paragraph{Lymphoma cohort.}
The multi-scanner lymphoma cohort consists of 16 H\&E-stained lymphoma slides from 8 patients. The unstained sections were stained with two H\&E protocols and scanned on four scanners at a site outside the institution where the tissue was collected: Leica Aperio AT2, Leica Aperio GT450, Hamamatsu NanoZoomer and PS2.
Each scan is available both as the scanner's raw output and as a colour-corrected (sRGB) version. The scans of each slide are registered to one another, and 300 tissue locations are sampled per slide, giving 4,800 tiles of $224 \times 224$ pixels at $0.5\,\mu$m/px that are paired across the four scanners.

\paragraph{PLISM.}
PLISM~\cite{ochi2024plism} is a public tissue microarray of 46 human tissue types. Consecutive sections were stained under 13 H\&E conditions, and each section was digitised on seven scanners (Hamamatsu NanoZoomer S360, S210, SQ and S60, Leica Aperio AT2 and GT450, Philips UFS), giving 91 slides. We use the registered release of~\cite{filiot2025h0mini}, in which the slides are aligned and tiled into 16,278 tiles of $224 \times 224$ pixels at $0.5\,\mu$m/px that are paired across all conditions, each labelled with its tissue type.

\paragraph{SCORPION.}
SCORPION~\cite{scorpion2025} is a public dataset of 48 H\&E slides, each digitised on five scanners (Leica Aperio AT2 and GT450, Roche Ventana DP200, 3DHistech Pannoramic 1000, Philips UFS B300), with ten aligned $800 \times 800\,\mu$m regions per slide. Following~\cite{filiot2026robustifying}, each region is split into $4 \times 4$ tiles resized to 224\,px, giving 7,680 tiles per scanner that are paired across the five scanners.

\section{Models}
\label{sec:models}

We study six frozen pathology foundation models with register tokens (Table~\ref{tab:models}): UNI2-h~\cite{chen2024uni} and our in-house ViT-g/14 (in-house model) have eight registers, and GenBio-PathFM~\cite{kapse2026genbio}, Virchow2~\cite{zimmermann2024virchow2}, H-optimus-0~\cite{hoptimus0} and Hibou-L~\cite{nechaev2024hibou} have four. For each image we take the class token, the mean of the patch tokens and every register token.
To rule out an overlap between pretraining and evaluation data, we check the documented pretraining sources of every model. None of them includes the three datasets used in our analysis (the lymphoma cohort, PLISM and SCORPION).

\begin{table}[!t]
\centering
\vspace{-0.2cm}
\tablestyle{3pt}{1.1}
\resizebox{\linewidth}{!}{%
\begin{tabular}{l|c|llc}
\multirow{2}{*}{Model} & \multirow{2}{*}{Reg.} & \multicolumn{3}{c}{Pretraining data} \\
& & Source & Access & \#WSIs \\
\shline
UNI2-h~\cite{chen2024uni}              & 8 & MGB, H\&E + IHC                               & Private & $>$350k$^a$ \\
GenBio-PathFM~\cite{kapse2026genbio}   & 4 & HistAI, TCGA, GTEx, REG2025                   & Public  & $\sim$177k  \\
Virchow2~\cite{zimmermann2024virchow2} & 4 & MSKCC + external consult cases, H\&E + IHC    & Private & 3.1M        \\
H-optimus-0~\cite{hoptimus0}           & 4 & $\sim$4,000 clinical practices, H\&E          & Private & $>$500k     \\
Hibou-L~\cite{nechaev2024hibou}        & 4 & H\&E + non-H\&E, human + veterinary           & Private & 1.14M       \\
\hline
\rowcolor{cvprblue!15}
\textbf{In-house}                      & \textbf{8} & \textbf{Institutional H\&E (37.8M tiles)} & \textbf{Private} & \textbf{--} \\
\end{tabular}%
}
\caption{\textbf{Models and their pretraining data:} Reg.: number of register tokens. $^a$The UNI2-h model card also states $>$300k.}
\label{tab:models}
\end{table}

\section{Metrics}
\label{sec:metrics}

Let $x_i^A$ and $x_i^B$ be a token of the same tile $i$ under two acquisition conditions $A$ and
$B$. All metrics are computed per token. In the tables of the acquisition-shift analysis, ``Registers'' denotes the register mean, \ie, the average of all register tokens of a model, which is the special case of register attention with $\lambda=1$ in \eqref{eq:ra_mix}.

\paragraph{Paired cosine.}
Imaging the same tissue under another condition should leave a robust token unchanged. We
therefore compute the cosine similarity between $x_i^A$ and $x_i^B$, averaged over all $N$ tiles:
\begin{equation}
  \mathrm{cos}_{AB} = \frac{1}{N}\sum_{i=1}^{N}
  \frac{\langle x_i^A, x_i^B\rangle}{\lVert x_i^A\rVert\,\lVert x_i^B\rVert}.
\end{equation}
A token that is insensitive to the acquisition keeps $\mathrm{cos}_{AB}$ close to 1.

\paragraph{$k$-NN mixing.}
$k$-NN mixing asks whether a token groups tiles by condition. We put the tiles of $A$ and $B$ together and, for every tile, look at the $k=16$ tiles whose tokens are most similar to it. If the token carries no trace of the acquisition, about half of these neighbours come from each condition; if it encodes the acquisition, they all come from the tile's own condition. We report the share of neighbours from the same condition, averaged over all tiles:
\begin{equation}
  \mathrm{mix}_{AB} = \frac{1}{|\mathcal{P}|}\sum_{p\in\mathcal{P}}
  \frac{1}{k}\sum_{q\in\mathcal{N}_k(p)} \mathbb{1}\!\left[c(q)=c(p)\right],
\end{equation}
where $\mathcal{P}$ is the set of all tiles, $\mathcal{N}_k(p)$ the neighbours of tile $p$ and $c(\cdot)$ the condition of a tile. A value of 0.5 means the two conditions are fully mixed and 1 that they are fully separated.

\paragraph{Relative drift.}
Relative drift compares two distances: how far the token of a tile moves when the same tile is imaged under another condition, and how far apart the tokens of two different tiles are under the same condition. Their ratio tells whether the acquisition changes the token more or less than a change of tissue does. With $\pi$ a random pairing of each tile with a different one under condition $A$,
\begin{equation}
  \mathrm{drift}_{AB} = \operatorname*{median}_{i}
  \frac{\lVert x_i^A - x_i^B\rVert}{\operatorname{median}_{j}\lVert x_j^A - x_{\pi(j)}^A\rVert}.
\end{equation}
A drift below 1 means that the acquisition changes the token less than a different tile would. Unlike the paired cosine, it does not reward a token that is nearly the same for every image, because such a token also has small distances between different tiles.

\paragraph{Cross-condition retrieval.}
Cross-condition retrieval asks whether a token still recognises the same tile after the acquisition changes. Following~\cite{filiot2026robustifying}, we take each tile under condition $A$, search among all tiles under condition $B$ for the one whose token is most similar, and count it as correct if it is the same tile:
\begin{equation}
  \mathrm{R@1}_{AB} = \frac{1}{N}\sum_{i=1}^{N}
  \mathbb{1}\!\left[\,\arg\max_{j}\, \cos(x_i^A, x_j^B) = i\,\right].
\end{equation}
A high R@1 requires a token both to change little under the shift and to keep different tiles apart, so a token that is nearly the same for every image cannot reach it.

\paragraph{Robustness Index.}
The Robustness Index~\cite{komen2025pathorob} asks whether the neighbours of a tile are organised by tissue type or by acquisition. We pool the tiles of all conditions and, for every tile, look at its $k=10$ nearest neighbours, excluding the same tile imaged under another condition. Among them, we count the neighbours of the same tissue type from another condition (SO) and those of another tissue type from the same condition (OS):
\begin{equation}
  \mathrm{RI} = \frac{\sum \mathrm{SO}}{\sum \mathrm{SO} + \sum \mathrm{OS}}.
\end{equation}
An RI close to 1 means that tiles are grouped by tissue type; an RI close to 0 means that they are grouped by acquisition.

\section{Single registers of all models}
\label{sec:supp_registers}

Table~\ref{tab:registers_full} extends Table~\ref{tab:registers} to all six models and adds cross-scanner retrieval (R@1). Most single registers are less affected by the scanner than the class token: on $k$-NN mixing, they are better in 84 of the 96 register--dataset pairs. The registers that transfer worst downstream (Fig.~\ref{fig:disc}a), UNI2-h's $r_4$, the in-house model's $r_3$, Hibou-L's $r_1$ and $r_2$ and Virchow2's $r_0$, all stand out here. UNI2-h's $r_4$ and Hibou-L's $r_1$ and $r_2$ separate the scanners more than the class token on most datasets and rarely retrieve the same tile (R@1 0.019--0.372), so they encode the scanner rather than the tissue. The in-house model's $r_3$ separates the scanners more than the class token on PLISM and SCORPION, and Virchow2's $r_0$ retrieves the worst of all its tokens (R@1 0.345--0.490). Conversely, the best single registers are often better than the register mean, \eg, $r_1$ and $r_2$ of UNI2-h reach an R@1 of 0.963--0.997, which suggests that weighting the registers rather than averaging them can help.

\begin{table*}[!t]
\centering
\def\hl{\cellcolor{cvprblue!18}}
\vspace{-0.2cm}
\tablestyle{4pt}{1.08}
\begin{tabular}{lcl|cc|cccccccc}
Model & \#Reg. & Data & CLS & Registers & $r_0$ & $r_1$ & $r_2$ & $r_3$ & $r_4$ & $r_5$ & $r_6$ & $r_7$ \\
\shline
\multicolumn{13}{l}{\textit{(a) $k$-NN mixing $\downarrow$ (0.5 = scanners fully mixed, 1 = fully separated)}} \\
\hline
\multirow{3}{*}{UNI2-h} & \multirow{3}{*}{8} & Lymphoma & 0.988 & 0.898 & 0.909 & 0.786 & 0.822 & \textbf{0.785} & \hl 0.998 & 0.853 & 0.827 & 0.986 \\
 &  & PLISM & 0.825 & 0.711 & 0.692 & \textbf{0.591} & 0.622 & 0.596 & \hl 0.925 & 0.656 & 0.646 & \hl 0.846 \\
 &  & SCORPION & 0.799 & 0.652 & 0.753 & 0.612 & 0.635 & 0.613 & \hl 0.918 & 0.628 & \textbf{0.605} & \hl 0.823 \\
\hline
\multirow{3}{*}{In-house} & \multirow{3}{*}{8} & Lymphoma & 0.985 & 0.895 & \textbf{0.821} & 0.911 & 0.944 & 0.928 & 0.929 & 0.923 & 0.886 & 0.910 \\
 &  & PLISM & 0.829 & 0.678 & \textbf{0.634} & 0.714 & 0.736 & \hl 0.850 & 0.750 & 0.686 & 0.703 & 0.720 \\
 &  & SCORPION & 0.825 & 0.717 & \textbf{0.669} & 0.754 & 0.796 & \hl 0.838 & 0.797 & 0.752 & 0.724 & 0.816 \\
\hline
\multirow{3}{*}{GenBio-PathFM} & \multirow{3}{*}{4} & Lymphoma & 0.909 & 0.826 & 0.854 & \textbf{0.674} & 0.816 & 0.789 & -- & -- & -- & -- \\
 &  & PLISM & 0.703 & 0.632 & 0.658 & \textbf{0.541} & 0.622 & 0.609 & -- & -- & -- & -- \\
 &  & SCORPION & 0.741 & 0.693 & 0.730 & \textbf{0.577} & 0.676 & 0.658 & -- & -- & -- & -- \\
\hline
\multirow{3}{*}{Virchow2} & \multirow{3}{*}{4} & Lymphoma & 0.910 & 0.712 & 0.798 & 0.763 & 0.753 & \textbf{0.701} & -- & -- & -- & -- \\
 &  & PLISM & 0.732 & 0.598 & 0.664 & 0.620 & 0.621 & \textbf{0.595} & -- & -- & -- & -- \\
 &  & SCORPION & 0.731 & 0.608 & 0.722 & 0.647 & 0.649 & \textbf{0.594} & -- & -- & -- & -- \\
\hline
\multirow{3}{*}{H-optimus-0} & \multirow{3}{*}{4} & Lymphoma & 0.949 & 0.818 & 0.843 & 0.837 & \textbf{0.816} & 0.821 & -- & -- & -- & -- \\
 &  & PLISM & 0.733 & 0.623 & 0.644 & 0.641 & \textbf{0.618} & 0.635 & -- & -- & -- & -- \\
 &  & SCORPION & 0.782 & \textbf{0.669} & 0.711 & 0.682 & 0.669 & 0.686 & -- & -- & -- & -- \\
\hline
\multirow{3}{*}{Hibou-L} & \multirow{3}{*}{4} & Lymphoma & 0.994 & 0.962 & 0.977 & \hl 0.996 & 0.993 & \textbf{0.931} & -- & -- & -- & -- \\
 &  & PLISM & 0.925 & 0.843 & 0.880 & \hl 0.957 & \hl 0.950 & \textbf{0.712} & -- & -- & -- & -- \\
 &  & SCORPION & 0.960 & 0.848 & 0.892 & \hl 0.973 & \hl 0.985 & \textbf{0.670} & -- & -- & -- & -- \\
\shline
\multicolumn{13}{l}{\textit{(b) Cross-scanner retrieval R@1 $\uparrow$}} \\
\hline
\multirow{3}{*}{UNI2-h} & \multirow{3}{*}{8} & Lymphoma & 0.812 & 0.942 & 0.852 & \textbf{0.963} & 0.963 & 0.962 & \hl 0.042 & 0.922 & 0.819 & \hl 0.809 \\
 &  & PLISM & 0.861 & 0.961 & 0.937 & \textbf{0.984} & 0.983 & 0.979 & \hl 0.138 & 0.962 & 0.875 & 0.903 \\
 &  & SCORPION & 0.991 & 0.986 & \hl 0.970 & \textbf{0.997} & 0.996 & 0.995 & \hl 0.280 & 0.996 & \hl 0.978 & \hl 0.983 \\
\hline
\multirow{3}{*}{In-house} & \multirow{3}{*}{8} & Lymphoma & 0.644 & 0.941 & 0.949 & 0.927 & 0.929 & 0.904 & 0.858 & 0.666 & 0.935 & \textbf{0.964} \\
 &  & PLISM & 0.887 & 0.922 & 0.914 & 0.937 & \textbf{0.942} & 0.931 & \hl 0.881 & \hl 0.756 & 0.937 & 0.899 \\
 &  & SCORPION & 0.973 & 0.982 & 0.976 & \textbf{0.992} & 0.991 & 0.988 & \hl 0.947 & \hl 0.815 & 0.988 & \hl 0.891 \\
\hline
\multirow{3}{*}{GenBio-PathFM} & \multirow{3}{*}{4} & Lymphoma & 0.869 & 0.917 & 0.921 & \hl 0.763 & \textbf{0.940} & 0.878 & -- & -- & -- & -- \\
 &  & PLISM & 0.885 & 0.921 & 0.935 & \hl 0.768 & \textbf{0.954} & \hl 0.860 & -- & -- & -- & -- \\
 &  & SCORPION & 0.970 & 0.984 & 0.974 & \hl 0.891 & \textbf{0.993} & \hl 0.960 & -- & -- & -- & -- \\
\hline
\multirow{3}{*}{Virchow2} & \multirow{3}{*}{4} & Lymphoma & \textbf{0.724} & 0.420 & \hl 0.345 & \hl 0.497 & \hl 0.362 & \hl 0.355 & -- & -- & -- & -- \\
 &  & PLISM & \textbf{0.829} & 0.549 & \hl 0.480 & \hl 0.622 & \hl 0.489 & \hl 0.493 & -- & -- & -- & -- \\
 &  & SCORPION & \textbf{0.908} & 0.625 & \hl 0.490 & \hl 0.717 & \hl 0.484 & \hl 0.588 & -- & -- & -- & -- \\
\hline
\multirow{3}{*}{H-optimus-0} & \multirow{3}{*}{4} & Lymphoma & 0.923 & 0.959 & \textbf{0.973} & \hl 0.901 & 0.940 & 0.969 & -- & -- & -- & -- \\
 &  & PLISM & 0.945 & 0.958 & \textbf{0.981} & \hl 0.917 & \hl 0.945 & 0.975 & -- & -- & -- & -- \\
 &  & SCORPION & 0.926 & 0.877 & \textbf{0.948} & \hl 0.813 & \hl 0.856 & \hl 0.918 & -- & -- & -- & -- \\
\hline
\multirow{3}{*}{Hibou-L} & \multirow{3}{*}{4} & Lymphoma & 0.022 & 0.430 & 0.226 & \hl 0.019 & 0.066 & \textbf{0.698} & -- & -- & -- & -- \\
 &  & PLISM & 0.376 & 0.822 & 0.406 & \hl 0.209 & \hl 0.185 & \textbf{0.898} & -- & -- & -- & -- \\
 &  & SCORPION & 0.385 & 0.963 & 0.703 & \hl 0.372 & \hl 0.300 & \textbf{0.986} & -- & -- & -- & -- \\
\end{tabular}
\caption{\textbf{Single registers of all six models under a scanner shift:} mean over all scanner pairs of each dataset. Bold: best value in the row. Shaded: a register that is more affected by the scanner than the class token. Models with four registers have no $r_4$--$r_7$.}
\label{tab:registers_full}
\end{table*}

\section{Scanner shift per tissue type}
\label{sec:supp_organ}

PLISM covers 46 tissue types, which lets us test whether the advantage of the registers depends on the tissue. Table~\ref{tab:organ} splits the PLISM scanner pairs by tissue type. The scanner affects some tissues more than others: the class token changes most in EBV-associated gastric cancer, lymph node, penis and colon adenocarcinoma, and least in renal cortex, pancreas, testis and jejunum (paired cosine 0.751--0.759 against 0.849--0.875). The register mean is more robust than the class token in every tissue type and on every metric, and it varies much less across tissues (paired cosine 0.928--0.964). The robustness of the registers therefore does not depend on the tissue type.

\begin{table*}[!t]
\centering
\vspace{-0.2cm}
\tablestyle{4pt}{1.05}
\begin{tabular}{lr|cc|cc|cc|cc}
 & & \multicolumn{2}{c|}{Cosine $\uparrow$} & \multicolumn{2}{c|}{Drift $\downarrow$} & \multicolumn{2}{c|}{R@1 $\uparrow$} & \multicolumn{2}{c}{$k$-NN mixing $\downarrow$} \\
Tissue & Tiles & CLS & Registers & CLS & Registers & CLS & Registers & CLS & Registers \\
\shline
EBV-associated gastric cancer & 428 & 0.751 & 0.928 & 0.571 & 0.417 & 0.793 & 0.858 & 0.920 & 0.796 \\
Lymph node & 399 & 0.753 & 0.943 & 0.563 & 0.366 & 0.747 & 0.786 & 0.942 & 0.822 \\
Penis & 328 & 0.755 & 0.934 & 0.568 & 0.396 & 0.808 & 0.881 & 0.914 & 0.804 \\
Colon adenocarcinoma & 212 & 0.759 & 0.936 & 0.564 & 0.387 & 0.838 & 0.918 & 0.848 & 0.715 \\
Urinary bladder & 291 & 0.761 & 0.936 & 0.563 & 0.395 & 0.779 & 0.860 & 0.908 & 0.786 \\
Neuroendocrine carcinoma & 410 & 0.765 & 0.932 & 0.555 & 0.394 & 0.759 & 0.803 & 0.904 & 0.804 \\
Dedifferentiated liposarcoma & 395 & 0.773 & 0.942 & 0.544 & 0.377 & 0.635 & 0.742 & 0.959 & 0.870 \\
Cerebral cortex & 402 & 0.774 & 0.937 & 0.535 & 0.390 & 0.548 & 0.681 & 0.926 & 0.856 \\
Skin & 334 & 0.777 & 0.942 & 0.539 & 0.367 & 0.776 & 0.852 & 0.855 & 0.718 \\
Myxofibroma & 395 & 0.781 & 0.933 & 0.530 & 0.389 & 0.581 & 0.657 & 0.964 & 0.893 \\
Hepatocellular carcinoma & 409 & 0.783 & 0.941 & 0.525 & 0.374 & 0.641 & 0.705 & 0.946 & 0.881 \\
Aorta & 261 & 0.785 & 0.937 & 0.531 & 0.376 & 0.687 & 0.774 & 0.915 & 0.793 \\
Esophageal SCC & 431 & 0.786 & 0.938 & 0.520 & 0.372 & 0.756 & 0.860 & 0.908 & 0.791 \\
Uterine cervix & 406 & 0.787 & 0.942 & 0.524 & 0.369 & 0.809 & 0.893 & 0.886 & 0.762 \\
Spleen & 313 & 0.790 & 0.938 & 0.520 & 0.372 & 0.731 & 0.821 & 0.904 & 0.775 \\
Thymoma & 426 & 0.791 & 0.933 & 0.520 & 0.401 & 0.742 & 0.830 & 0.903 & 0.789 \\
Thyroid & 543 & 0.794 & 0.943 & 0.509 & 0.354 & 0.733 & 0.794 & 0.886 & 0.780 \\
Metastatic colorectal cancer & 429 & 0.795 & 0.950 & 0.509 & 0.329 & 0.761 & 0.824 & 0.929 & 0.813 \\
Major salivary gland & 280 & 0.796 & 0.942 & 0.512 & 0.361 & 0.841 & 0.908 & 0.834 & 0.703 \\
Uterine corpus & 386 & 0.799 & 0.949 & 0.505 & 0.337 & 0.815 & 0.881 & 0.883 & 0.766 \\
GIST & 406 & 0.802 & 0.939 & 0.503 & 0.373 & 0.624 & 0.646 & 0.944 & 0.851 \\
Renal clear cell carcinoma & 413 & 0.804 & 0.948 & 0.494 & 0.344 & 0.687 & 0.782 & 0.944 & 0.858 \\
Corpus luteum & 369 & 0.806 & 0.948 & 0.500 & 0.353 & 0.800 & 0.874 & 0.896 & 0.769 \\
Prostate & 407 & 0.807 & 0.952 & 0.491 & 0.331 & 0.787 & 0.872 & 0.903 & 0.795 \\
Left ventricle & 378 & 0.809 & 0.947 & 0.484 & 0.344 & 0.633 & 0.784 & 0.924 & 0.825 \\
Pituitary gland & 427 & 0.811 & 0.946 & 0.496 & 0.361 & 0.718 & 0.799 & 0.945 & 0.875 \\
Stomach & 279 & 0.811 & 0.942 & 0.491 & 0.364 & 0.808 & 0.867 & 0.866 & 0.735 \\
Esophagus & 214 & 0.812 & 0.948 & 0.487 & 0.336 & 0.777 & 0.871 & 0.840 & 0.700 \\
Follicle & 373 & 0.813 & 0.952 & 0.489 & 0.327 & 0.676 & 0.803 & 0.939 & 0.841 \\
Bronchus & 310 & 0.813 & 0.945 & 0.485 & 0.351 & 0.811 & 0.888 & 0.805 & 0.674 \\
Liver & 436 & 0.825 & 0.959 & 0.459 & 0.310 & 0.599 & 0.712 & 0.956 & 0.880 \\
Renal medulla & 362 & 0.828 & 0.959 & 0.450 & 0.305 & 0.745 & 0.803 & 0.918 & 0.824 \\
Cartilage & 200 & 0.842 & 0.957 & 0.419 & 0.292 & 0.723 & 0.843 & 0.818 & 0.699 \\
Skeletal muscle & 260 & 0.844 & 0.959 & 0.432 & 0.314 & 0.518 & 0.646 & 0.966 & 0.878 \\
Placenta & 401 & 0.846 & 0.957 & 0.417 & 0.304 & 0.725 & 0.826 & 0.937 & 0.838 \\
Renal cortex & 402 & 0.849 & 0.964 & 0.420 & 0.273 & 0.673 & 0.709 & 0.950 & 0.871 \\
Pancreas & 309 & 0.853 & 0.964 & 0.408 & 0.271 & 0.714 & 0.754 & 0.913 & 0.811 \\
Testis & 208 & 0.871 & 0.962 & 0.385 & 0.288 & 0.773 & 0.887 & 0.892 & 0.762 \\
Jejunum & 402 & 0.875 & 0.964 & 0.381 & 0.278 & 0.839 & 0.876 & 0.908 & 0.786 \\
\end{tabular}
\caption{\textbf{Scanner shift per PLISM tissue type:} tissue types with at least 200 tiles; mean over the six models and the six scanner pairs (AT2 versus each other scanner, same stain). Rows are sorted by the paired cosine of the class token, most affected first.}
\label{tab:organ}
\end{table*}

\section{Augmentation and acquisition shift}
\label{sec:supp_aug}

Table~\ref{tab:aug} gives the full results behind the augmentation analysis of the main text, which tests whether colour-based augmentation can remove the acquisition shift. The images of one scanner (lymphoma cohort, PLISM, SCORPION) or one stain (PLISM) are augmented with colour jitter, HED stain jitter or grayscale and compared with the unaugmented images of the other condition; each value is the change caused by the augmentation. Colour and HED jitter change every metric only slightly, for both the class token and the register mean, and grayscale makes the shift worse. Colour-based augmentation therefore has little effect on the acquisition shift.

\begin{figure*}[!t]
\centering
\includegraphics[width=\linewidth]{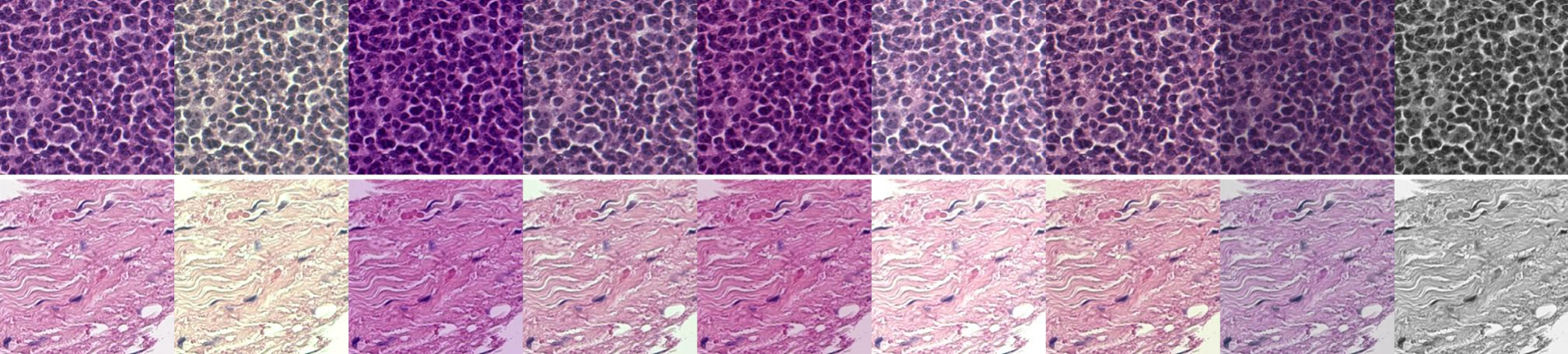}
\caption{\rev{\textbf{Examples of the augmentations:} a lymphoma tile (AT2, top) and a PLISM tile (GMH stain, AT2, bottom); columns from left: (1) original, (2--7) six independent draws of HED jitter, (8) colour jitter, (9) grayscale.}}
\label{fig:aug_examples}
\end{figure*}

\rev{\emph{Augmentation parameters.} Colour jitter changes brightness, contrast and saturation by up to 0.3 and hue by up to 0.1 (torchvision \texttt{ColorJitter}). HED jitter is HED-light~\cite{tellez2019quantifying} with the implementation of its authors: the tile is converted to optical density, $\mathrm{OD}=-\log(I+2)$ with intensities $I\in[0,1]$, and separated into haematoxylin, eosin and DAB with the fixed Ruifrok--Johnston stain matrix; each stain channel $s$ becomes $s(1+\sigma)+b$ with $\sigma,b\sim U(-0.05,0.05)$ drawn independently per channel and tile, and the result is converted back to RGB and clipped. As in the original, tiles whose mean intensity lies outside $[0.15,0.85]$ are left unchanged. Grayscale replaces the tile by its luminance in all three channels. Fig.~\ref{fig:aug_examples} shows examples.}

\begin{table*}[!t]
\centering
\def\hl{\cellcolor{cvprblue!12}}
\vspace{-0.2cm}
\tablestyle{4pt}{1.08}
\resizebox{\linewidth}{!}{%
\begin{tabular}{ll|cccc|cccc|cccc|cccc}
 & & \multicolumn{4}{c|}{Lymphoma} & \multicolumn{4}{c|}{PLISM} & \multicolumn{4}{c|}{SCORPION} & \multicolumn{4}{c}{PLISM stain} \\
Token & Augmentation & $\Delta$cos$\uparrow$ & $\Delta$drift$\downarrow$ & $\Delta$R@1$\uparrow$ & $\Delta$mix$\downarrow$ & $\Delta$cos$\uparrow$ & $\Delta$drift$\downarrow$ & $\Delta$R@1$\uparrow$ & $\Delta$mix$\downarrow$ & $\Delta$cos$\uparrow$ & $\Delta$drift$\downarrow$ & $\Delta$R@1$\uparrow$ & $\Delta$mix$\downarrow$ & $\Delta$cos$\uparrow$ & $\Delta$drift$\downarrow$ & $\Delta$R@1$\uparrow$ & $\Delta$mix$\downarrow$ \\
\shline
\multirow{3}{*}{CLS} & + Colour jitter & -0.017 & \textbf{-0.108} & \textbf{+0.020} & \textbf{-0.006} & -0.018 & +0.017 & -0.003 & \textbf{-0.006} & -0.016 & +0.024 & \textbf{+0.022} & \textbf{-0.003} & -0.013 & +0.014 & -0.017 & +0.003 \\
 & + HED jitter & \rev{-0.017} & \textbf{\rev{-0.102}} & \textbf{\rev{+0.025}} & \textbf{\rev{-0.008}} & \rev{-0.023} & \rev{+0.024} & \rev{-0.002} & \textbf{\rev{-0.017}} & \rev{-0.025} & \rev{+0.030} & \textbf{\rev{+0.024}} & \textbf{\rev{-0.005}} & \rev{-0.054} & \rev{+0.042} & \rev{-0.053} & \rev{+0.003} \\
 & + Grayscale & -0.170 & +0.013 & -0.026 & +0.016 & -0.165 & +0.196 & -0.047 & +0.083 & -0.177 & +0.261 & -0.067 & +0.106 & -0.151 & +0.159 & -0.045 & +0.078 \\
\hline
\multirow{3}{*}{Registers} & \hl + Colour jitter & \hl -0.007 & \hl +0.012 & \hl \textbf{+0.026} & \hl \textbf{-0.004} & \hl -0.009 & \hl +0.022 & \hl -0.006 & \hl +0.003 & \hl -0.009 & \hl +0.023 & \hl \textbf{+0.001} & \hl +0.004 & \hl -0.007 & \hl +0.014 & \hl -0.010 & \hl +0.007 \\
 & \hl + HED jitter & \hl \rev{-0.007} & \hl \rev{+0.014} & \hl \textbf{\rev{+0.021}} & \hl \textbf{\rev{-0.010}} & \hl \rev{-0.008} & \hl \rev{+0.023} & \hl \rev{-0.006} & \hl \textbf{\rev{-0.008}} & \hl \rev{-0.008} & \hl \rev{+0.025} & \hl \textbf{\rev{+0.001}} & \hl \textbf{\rev{-0.002}} & \hl \rev{-0.015} & \hl \rev{+0.038} & \hl \rev{-0.033} & \hl \rev{+0.011} \\
 & \hl + Grayscale & \hl -0.057 & \hl +0.198 & \hl -0.093 & \hl +0.059 & \hl -0.047 & \hl +0.165 & \hl -0.080 & \hl +0.115 & \hl -0.051 & \hl +0.199 & \hl -0.102 & \hl +0.152 & \hl -0.045 & \hl +0.143 & \hl -0.065 & \hl +0.118 \\
\end{tabular}%
}
\caption{\textbf{Effect of augmentation on the acquisition shift:} change relative to no augmentation, mean over the six models. Lymphoma, PLISM, SCORPION: scanner pairs (PLISM: GMH stain); PLISM stain: GMH versus the other 12 stains on AT2. Arrows give the direction of improvement. Shaded: registers. Bold: an improvement.}
\label{tab:aug}
\end{table*}

\section{Downstream task settings}
\label{sec:supp_exp2}

\paragraph{PANDA.}

\emph{Data.} PANDA development set~\cite{bulten2022panda}, all slides for which tissue patches are
available: 5,160 Radboud and 5,455 Karolinska slides, ISUP grade 0--5 (six classes).
\emph{Patches and features.} We use the tissue patch coordinates released with the UNI2-h PANDA
features~\cite{chen2024uni} (256$\times$256 pixels at the highest resolution, \ie, 20$\times$) and
extract every token of every model ourselves on the same patches: each patch is resized to
224$\times$224 (bilinear) and normalised with the statistics of the respective model; the model is
frozen. The class token and each single register are used on their own; register attention reads all registers of a patch
(Sec.~\ref{sec:regattn}) and is trained jointly with the ABMIL model.
\emph{Model and training.} Gated-attention ABMIL~\cite{ilse2018abmil} (projection to 512 dimensions,
attention dimension 384, dropout 0.25) with a linear six-class head, cross-entropy loss, AdamW
(learning rate $10^{-4}$, weight decay $10^{-2}$), cosine schedule, batch size 8, gradient clipping at 1.0,
at most 20 epochs; the epoch with the lowest validation loss is kept. Register attention adds a trainable module in front
of ABMIL, so its learning rate is set separately to $2.5\times10^{-5}$, with all other settings unchanged (Table~\ref{tab:ablation}).
\emph{Splits and evaluation.} Ten random folds of the Radboud slides (seed 1), each split 80/10/10 into
training, validation and test (4,128 / 516 / 516 slides); the ten fold models are each evaluated on all
Karolinska slides and we report QWK over the folds.

\paragraph{BRAF.}

\emph{Data.} Colorectal cancer patients with H\&E slides and BRAF status: TCGA (COAD and READ) for training, 501 patients (58 mutant); CPTAC-COAD, 106 patients (16 mutant), and SurGen SR386~\cite{myles2025surgen}, 426 patients (47 mutant), as external test cohorts. TCGA and CPTAC labels come from cBioPortal (\texttt{coadread\_tcga\_pan\_can\_atlas\_2018}, \texttt{coad\_cptac\_2019}): a patient is positive if any BRAF mutation is reported in the study's mutation profile, and only sequenced samples are labelled. SurGen labels come from the cohort's \texttt{braf\_mutant\_status} (any reported mutation positive, wild type negative, failed assays removed). Every model uses the same patients.
\emph{Patches and features.} TCGA and CPTAC: the tissue patch coordinates released with the UNI2-h features~\cite{chen2024uni} (256~px at 20$\times$, \ie, a $512\times512$ region read at 40$\times$ and resized to 256); SurGen: our own tissue tiling with the same 128~$\mu$m field of view. Each patch is resized to 224$\times$224 and normalised with the statistics of the respective model, and every token is extracted by us from the frozen model. The slides of a patient are concatenated into one bag. The class token and each single register are used on their own; register attention reads all registers of a patch (Sec.~\ref{sec:regattn}) and is trained jointly with CLAM-SB.
\emph{Model and training.} The training code of~\cite{raju2026cit} in its baseline configuration (without its CIT descriptors), with BRAF status as the label: CLAM-SB~\cite{lu2021clam} with hidden dimension 256, binary cross-entropy, Adam (learning rate $10^{-4}$, weight decay $10^{-5}$), one patient per step, 20 epochs; the checkpoint with the highest validation AUC is kept.
\emph{Splits and evaluation.} Five stratified folds of the TCGA patients (seed 42). On each external cohort the predicted probabilities of the five fold models are averaged and the AUC of this ensemble is reported.

\paragraph{MIDOG++.}

\emph{Data.} The 150 human breast cancer slides of MIDOG++~\cite{aubreville2023midogpp} (one laboratory; 50 slides each on Hamamatsu XR, Hamamatsu S360 and Aperio CS2). Every annotated cell of the two classes ``mitotic figure'' (1,721) and ``hard negative'' (2,714) is one sample: 1,175 cells on Hamamatsu XR, 1,648 on Hamamatsu S360 and 1,612 on Aperio CS2. Every model uses the same cells.
\emph{Patches and features.} A $128\times128$ pixel crop centred on the cell's bounding box at the native resolution of the region of interest (zero-padded at the border), resized to $224\times224$ (bicubic) and normalised with the statistics of the respective model; every token is extracted by us from the frozen model. The class token and each single register are used on their own; register attention reads all registers of a crop (Sec.~\ref{sec:regattn}), here with $\lambda=1$.
\emph{Model and training.} Logistic regression on the standardised token (feature-wise mean and variance from the training cells); the inverse regularisation strength $C$ is chosen from 10 log-spaced values in $[10^{-6}, 10^{3}]$ by balanced accuracy on the validation cells.
\emph{Splits and evaluation.} The cells of the two Hamamatsu scanners are split by slide into 70/10/20 training, validation and a held-out set; all Aperio CS2 cells form the OOD test set. We repeat this with five random slide splits (seed 1) and report balanced accuracy and AUC (mean).

\paragraph{DLBCL cell of origin.}
\emph{Data.} Training uses 363 H\&E slides of diffuse large B-cell lymphoma (DLBCL), each labelled with its cell of origin, germinal centre B-cell (GCB) or non-GCB, scanned in-house on Aperio GT450 and Pramana scanners. The three OOD test sets are cohorts that are not used for training: the external consult cases (GT450/Pramana; 65 slides, 33 GCB and 32 non-GCB; \rev{prepared at other institutions and received either already stained or as unstained sections that we stained in-house,} and scanned in-house on the same scanners as the training slides; no slide overlaps with the training slides) and the two external cohorts external lab 1 (AT2; a different staining; 78 slides) and external lab 2 (GT450; a different staining, scanned at another laboratory; 75 slides). Only the external-lab slides with a cell-of-origin label are evaluated: 46 for external lab 1 (15 GCB) and 45 for external lab 2 (14 GCB). Every model uses the same slides.
\emph{Patches and features.} The $256\times256$ pixel tiles at $20\times$ magnification provided with each cohort, resized to $224\times224$ (bicubic) and normalised with the statistics of the respective model; every token is extracted by us from the frozen model, and each slide is the bag of the chosen token of all its tiles. The class token and each single register are used on their own; register attention reads all registers of a tile (Sec.~\ref{sec:regattn}) and is trained jointly with CLAM-SB.
\emph{Model and training.} CLAM-SB~\cite{lu2021clam} (small) with the training code of the group that defined the task: Adam, learning rate $5\times10^{-6}$, weight decay $10^{-5}$, dropout 0.9, cross-entropy bag loss (weight 0.7) and instance loss with $B=32$, class-weighted sampling of the slides, 80 epochs without early stopping (the model after the last epoch is kept), seed 1.
\emph{Splits and evaluation.} The two official splits of the 363 slides into training, validation and test (179/94/90 and 179/93/91 slides); one model is trained per split. On each OOD test set the slide probability is the mean of the two split models, and we report the AUC with non-GCB as the positive class, for each OOD test set separately.

\paragraph{CRC-100K.}
\emph{Data.} NCT-CRC-HE-100K~\cite{kather2019crc}: 100,000 tiles of $224\times224$ pixels at 0.5\,\textmu m per pixel from 86 colorectal slides (NCT Heidelberg and UMM Mannheim), nine classes (adipose, background, debris, lymphocytes, mucus, smooth muscle, normal mucosa, stroma, tumour epithelium), Macenko-normalised. The OOD test set is NCT-CRC-HE-100K-NONORM, the same cohort released without colour normalisation (100,000 tiles, the same number per class). Every model uses the same tiles.
\emph{Patches and features.} The tiles as distributed, resized to $224\times224$ (bicubic) and normalised with the statistics of the respective model; every token is extracted by us from the frozen model. The class token and each single register are used on their own; register attention reads all registers of a tile (Sec.~\ref{sec:regattn}).
\emph{Model and training.} The official linear-probe code of UNI~\cite{chen2024uni}: multinomial logistic regression on the unstandardised token, trained with L-BFGS for at most 1,000 iterations from a zero initialisation, with an L2 penalty of fixed cost $D\cdot 9/100$ for a token of dimension $D$ (no hyperparameter search). Register attention is optimised jointly with this linear layer, with the same loss, penalty and optimiser.
\emph{Splits and evaluation.} The probe is trained on all 100,000 normalised tiles and tested on all 100,000 NONORM tiles. We report balanced accuracy, the metric of the CRC-100K-Raw benchmark.

\end{document}